%% file: actRefiner.tex
\documentclass[10pt,twocolumn,letterpaper]{article}
\usepackage[pagenumbers]{cvpr}
\input{preamble}

\usepackage{placeins}
\definecolor{cvprblue}{rgb}{0.21,0.49,0.74}
\usepackage[breaklinks,colorlinks,allcolors=cvprblue]{hyperref}
\def\confName{CVPR}
\def\confYear{2027}
\title{ActRefiner: Spatially Grounded Action Conditioning for Precise Action Following in World Models}
\author{
Changhao Ju\textsuperscript{1,*},
Donghai Hong\textsuperscript{2,*},
Yangbo Bian\textsuperscript{2,*}\\
Yaodong Yang\textsuperscript{2},
Juntao Dai\textsuperscript{2,3},
Jiaming Ji\textsuperscript{2,3},
Boyuan Chen\textsuperscript{2,3,\dag}\\[4pt]
{\small\textsuperscript{1}Beihang University}\quad
{\small\textsuperscript{2}Institute for Artificial Intelligence, Peking University}\\
{\small\textsuperscript{3}Physis AI}\\[3pt]
{\footnotesize\textsuperscript{*}Equal contribution.\quad
\textsuperscript{\dag}Corresponding author: \texttt{boyuan@physis-ai.com}}
}
\newcommand{\codeurl}{https://actrefiner.github.io/}
\hypersetup{
  pdftitle={ActRefiner: Spatially Grounded Action Conditioning for Precise Action Following in World Models},
  pdfauthor={Changhao Ju, Donghai Hong, Yangbo Bian, Yaodong Yang, Juntao Dai, Jiaming Ji, Boyuan Chen}
}
\begin{document}

\maketitle

\begin{abstract}
World models learn real-world causal dynamics from action-conditioned videos, offering a path toward more advanced intelligence.
As world models are increasingly applied to data generation, motion planning, and policy evaluation in robotics, greater demands are placed on their ability to faithfully model action-conditioned visual outcomes.
However, existing methods largely prioritize visual quality over modeling the causal consequences of input actions. As a result, these models may generate visually plausible futures that do not faithfully follow the given actions.
To address this limitation, we propose \method{}, an efficient plug-and-play module that enables predicted futures to follow the given actions more faithfully. 
\method{} spatially reweights the model’s existing action-conditioning signals, concentrating them in action-relevant regions. 
Implemented as a Transformer with at most 200M parameters, ActRefiner requires only a single training run and can then be deployed across diverse world models.
Meanwhile, we introduce \bench{}, the first trajectory-based benchmark for precise action following in action-conditioned world models. 
By comparing generated and simulator keypoint trajectories, \bench{} directly evaluates action-following fidelity and sensitivity to action perturbations without relying on black-box VLM judges. 
Across 9 world models, \bench{} reveals that existing models struggle to faithfully respond to subtle action changes, with average errors of 69.8\% in direction and 108.8\% in magnitude.
Across 9 world models, the same \method{} improves the aggregate action-following score by 21.0\% while preserving video quality in every setting. This improved action fidelity further translates into downstream utility, increasing the F1 score of VLA outcome prediction by 9.8\% over the corresponding unrefined world models. Notably, \method{} also mitigates optimistic bias in world-model-based policy evaluation, reducing false-success predictions by 28.7\% on average.
\end{abstract}
\begin{center}
  \small\textbf{Code repository:}\\
  \expandafter\url\expandafter{\codeurl}
\end{center}
\begin{figure}[t]
  \centering
  \includegraphics[width=\linewidth]{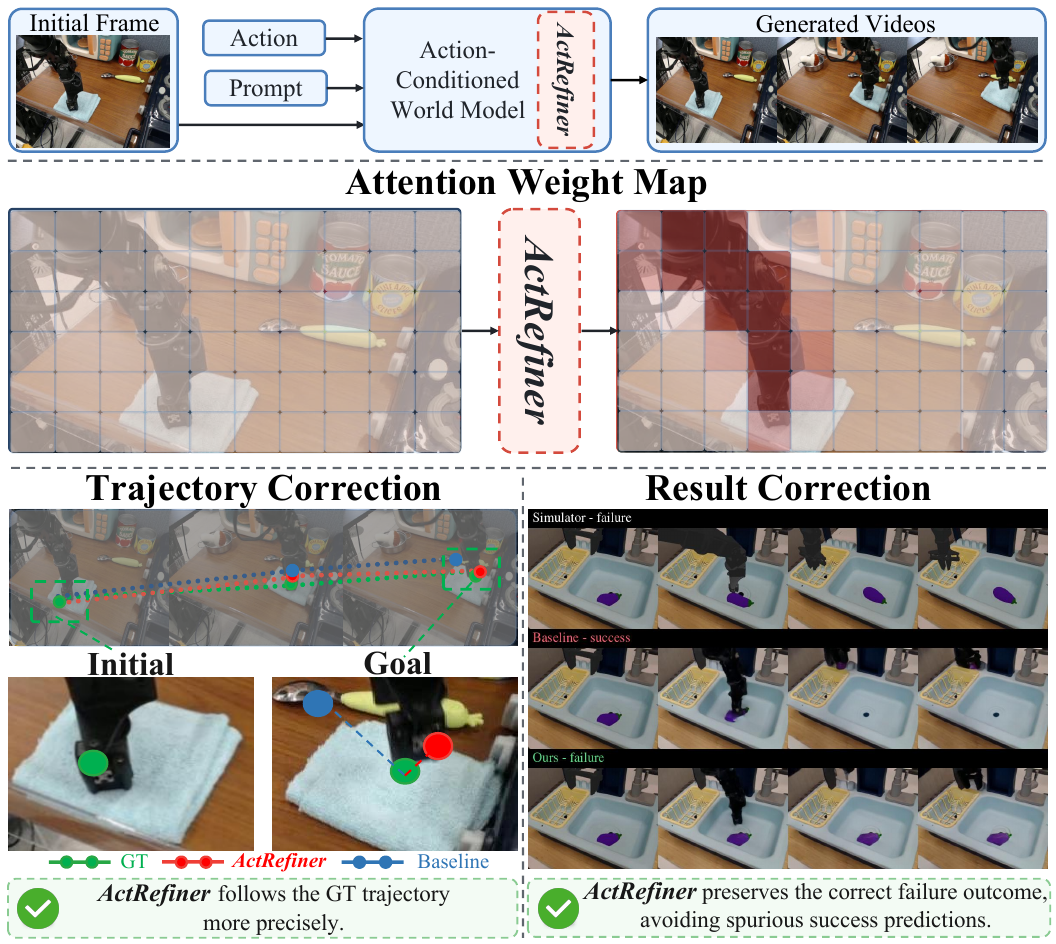}
  \caption{\method{} selectively strengthens conditioning around the robot and its interaction region while preserving the background. Bottom left: the trajectory produced by \method{} (red) follows the ground-truth trajectory (green) more closely than uniform conditioning (blue), including at the goal. Bottom right: the baseline may produce an over-optimistic success prediction even when the simulator rollout fails, while \method{} is better able to preserve the action-consistent outcome, reducing such spurious success predictions.}
  \label{fig:overview}
\end{figure}

\section{Introduction}

With the growing application of video world models in robotics and embodied intelligence, accurately modeling action-conditioned causal dynamics has become increasingly important~\cite{yang2024unisim,zhu2025irasim,agarwal2025cosmos,rigter2024avid,guo2026ctrlworldcontrollablegenerativeworld,gao2026dreamdojo}. Visual plausibility alone is insufficient: from the same initial state, multiple futures may be plausible, and the given action specifies which future the model should predict~\cite{ha2018world,hafner2019learning,hafner2023mastering,babaeizadeh2017stochastic}. We refer to the ability to predict this action-consistent future as action following.

Recent action-conditioned world models condition video-generation backbones ~\cite{yan2021videogpt,ho2022video,singer2022make,blattmann2023align,ma2024latte,yang2025cogvideox,kong2024hunyuanvideo,brooks2024sora} on actions via attention or AdaLN modulation~\cite{zhu2025irasim,wang2025learning,quevedo2025worldgym,guo2026ctrlworldcontrollablegenerativeworld,gao2026dreamdojo}. However, robot actions typically induce localized visual changes around the manipulator, manipulated objects, and their interaction regions. Existing methods instead treat actions primarily as global conditioning signals: AdaLN applies spatially uniform modulation across visual tokens, while attention-based conditioning leaves the spatial distribution of action influence implicit~\cite{zhu2025irasim,quevedo2025worldgym,guo2026ctrlworldcontrollablegenerativeworld,li2025worldevalworldmodelrealworld,gao2026dreamdojo}. Consequently, global action conditioning can weaken action-dependent responses in action-relevant regions while introducing unintended changes in action-irrelevant regions. The resulting futures may remain visually coherent yet fail to follow the action, while introducing unsupported changes in action-irrelevant regions or exhibiting an optimistic bias toward successful outcomes, particularly for counterfactual or unsuccessful action trajectories~\cite{gao2026dreamdojo,li2025worldevalworldmodelrealworld,wu2026oscaromniembodimentactionconditionedworld,xie2019improvisation,guo2026vlaw}.

\begin{center}
  \emph{How can an action-conditioned world model faithfully capture the causal effect of a given action?}
\end{center}

To address this limitation, we propose \method{}, an efficient, plug-and-play module for action-conditioned world models. As illustrated in Fig.~\ref{fig:overview}, \method{} spatially reweights the model's existing action-conditioning signals, strengthening responses around robot interaction boundaries while preserving the backbone's original behavior in action-irrelevant regions. Implemented as a Transformer with at most 200M parameters, \method{} is trained only once and can then be integrated into different world models without retraining their backbones. Across models with diverse action-conditioning mechanisms and embodiments, the same \method{} consistently improves action-following fidelity while preserving video quality.

To further assess action following in action-conditioned world models, we introduce \bench{}, the first benchmark designed to evaluate sensitivity to action perturbations. \bench{} comprises two complementary settings: Action Perturbation applies 137 perturbation magnitudes along each of three end-effector translation axes to eight representative base actions, while Action Diversity evaluates 100 actions for each of three embodiments. Both settings require quantitative measurements that VLM-based evaluators~\cite{li2026worldmodelbench,qin2024worldsimbench}, despite being useful for high-level outcome assessment such as task success, cannot provide. \bench{} therefore tracks corresponding keypoints~\cite{karaev2025cotracker3} in paired generated and simulator rollouts to quantify sensitivity to controlled action perturbations and action-following fidelity across diverse actions.

\noindent\textbf{Our key contributions are summarized as follows:}
\begin{itemize}
\item \textbf{\method{}, Plug-and-play module for Model-agnostic action-following refinement:}
We propose \method{}, a simple and embodiment-agnostic module that can be integrated into different upstream world models. \method{} can be directly deployed across open-source world models after a single training run. Experiments show that \method{} consistently improves action-following fidelity (\textbf{21.0\%}) and visual realism (\textbf{7.4\%}). Specifically, \method{} reduces trajectory magnitude error by up to \textbf{94.0\%} on OSCAR.

\item \textbf{\bench{}, The first trajectory-based action-conditioned world models benchmark.}
We introduce \bench{}, which uses trajectory-based metrics to evaluate sensitivity to action perturbations and action-following fidelity. Across nine backbones and three embodiments, the highest cosine similarity between generated and simulator responses to the same perturbation is only $0.780$, while the average directional and magnitude errors under perturbations reach $69.8\%$ and $108.8\%$, respectively. DreamDojo 14B achieves an endpoint-direction score of $0.920$ but a perturbation-direction score of only $0.247$, showing that an accurate endpoint does not imply an accurate trajectory.

\item \textbf{One More Thing: Real Deployment Optimistic Bias Detection and Mitigation.}
As policy evaluators in embodied robotics, action-conditioned world models exhibit an optimistic bias toward failed actions~\cite{xie2019improvisation,guo2026vlaw}. \method{} suppresses such spurious effects on action-irrelevant regions, enabling the predicted outcomes to respond more faithfully to the input actions and reducing the false-success prediction rate by \textbf{28.7\%} on average.

\end{itemize}

\section{Preliminary}
Following the formulation of UniSim~\cite{yang2024unisim}, an action-conditioned world model predicts a future visual rollout $\hat{x}_{1:T}\sim p_\theta(\,\cdot\mid x_{\leq 0},a_{1:T})$ from an observed context $x_{\leq 0}$ and an action sequence $a_{1:T}$. Here, $a_{1:T}\in\mathbb{R}^{T\times d_a}$ is a low-dimensional control sequence, while $x_{1:T}\in\mathbb{R}^{T\times H\times W\times C}$ lies on a dense spatiotemporal grid. Thus, the action sequence has no explicit spatial alignment with the predicted video.


\begin{figure*}[t]
  \centering
  \includegraphics[width=\textwidth]{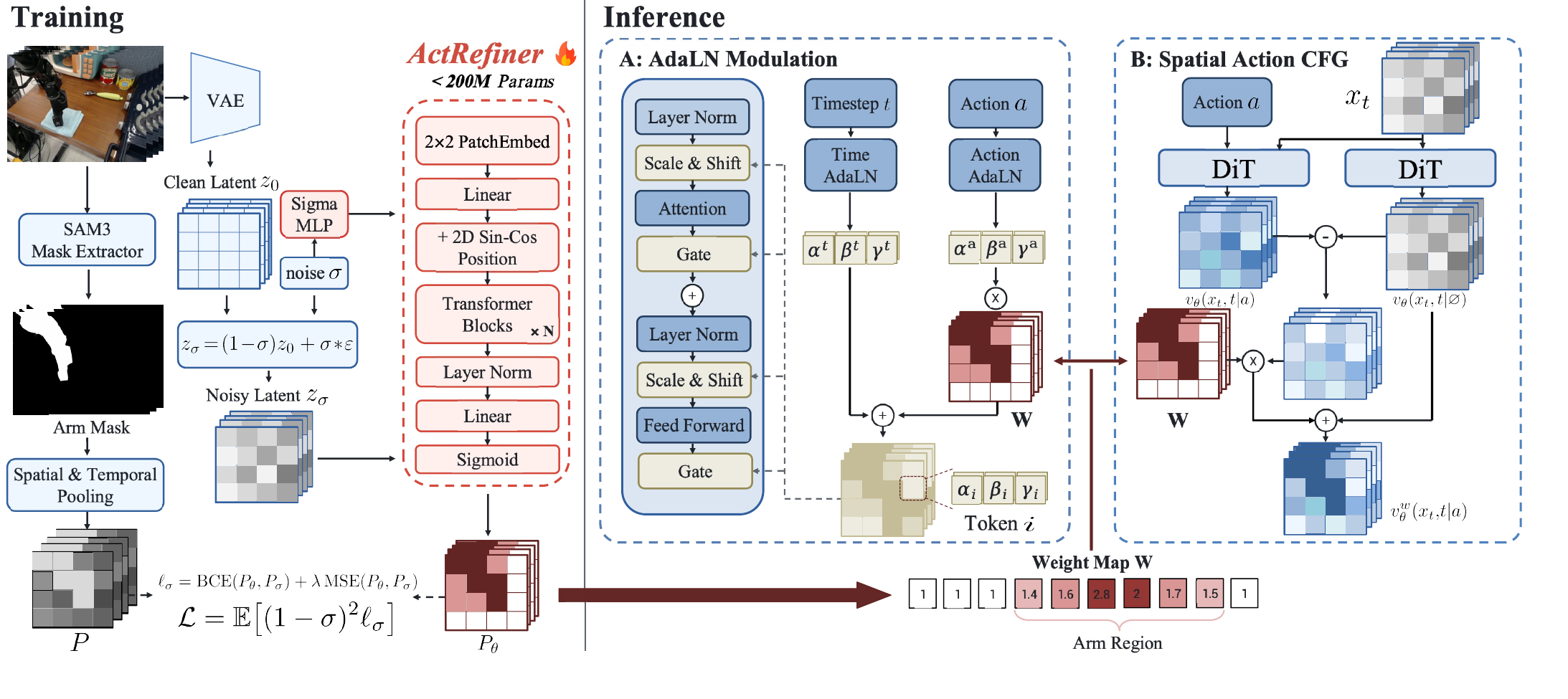}
  \caption{\textbf{Overview of \method{}.} Left: SAM~3 masks are pooled into token support $P$ and supervise the spatial module on noisy latent $z_\sigma$, producing $P_\theta$. Right: $P_\theta$ is converted into weight map $W$ and injected through either AdaLN modulation or spatial action CFG. Blue modules are frozen and red modules are trainable.}
  \label{fig:method}
\end{figure*}

\section{\shortmethod{}}
\method{} is a plug-and-play spatial module that strengthens the native action signal of a pretrained world model without updating its backbone. As illustrated in Fig.~\ref{fig:method}, it first predicts an interpretable arm-support map from the current noisy latent and then uses this map to spatialize either AdaLN action modulation or action CFG.


\subsection{Noise-aware arm-support prediction}

For a robot video, the frozen VAE produces a clean latent $z_0$,
while SAM~3 extracts an arm mask that is pooled into soft
token-level support $P$. We construct the noisy latent and
noise-aware support target as
\begin{align}
    z_\sigma &= (1-\sigma)z_0+\sigma\epsilon, \\
    P_\sigma &= (1-\sigma^\gamma)P+\sigma^\gamma\pi,
\end{align}
where $\epsilon\sim\mathcal{N}(0,I)$, $\sigma\in[0,1]$,
and $\pi$ is a fixed arm-support prior. As noise increases,
the target progressively approaches the prior to reflect
reduced spatial evidence. The spatial module predicts
$P_\theta=\method{}(z_\sigma,\sigma)$ and is optimized with
\begin{align}
    \ell_\sigma
    &= \operatorname{BCE}(P_\theta,P_\sigma)
       +\lambda\operatorname{MSE}(P_\theta,P_\sigma), \\
    \mathcal{L}
    &= \mathbb{E}\bigl[(1-\sigma)^2\ell_\sigma\bigr],
\end{align}
where $\operatorname{BCE}$ upweights foreground tokens
identified by $P>0.5$, and $(1-\sigma)^2$ downweights
high-noise samples. Training hyperparameters are provided
in the supplementary material.


\subsection{Spatial action injection}

At each denoising step, the support map defines the spatial action weight as $W=1+(b-1)P_\theta$, where $b$ controls the action strength and $b=1$ recovers the original model.

\paragraph{AdaLN modulation.}
Let $(\alpha^t,\beta^t,\gamma^t)$ and $(\alpha^a,\beta^a,\gamma^a)$ be the time and action AdaLN parameters. For token $i$, \method{} modifies only the action branch:\((\alpha_i,\beta_i,\gamma_i)=(\alpha^t,\beta^t,\gamma^t)+W_i(\alpha^a,\beta^a,\gamma^a).\)

\paragraph{Spatial action CFG.}
For sampler-side injection, we spatially scale the action-only denoising direction:
\(
v_\theta^w(x_t,t\mid a)=v_\theta(x_t,t\mid\varnothing)+W\odot\!\left[v_\theta(x_t,t\mid a)-v_\theta(x_t,t\mid\varnothing)\right].
\)
Both interfaces preserve the frozen backbone and reduce exactly to its native action conditioning when $W=1$.

\section{\shortbench{}}
We introduce \bench{}, the first trajectory-based benchmark for precise action following in action-conditioned world models. It evaluates sensitivity to action perturbations and action-following fidelity across diverse actions without relying on black-box judges.

\begin{figure*}[t]
  \centering
  \includegraphics[width=\textwidth]{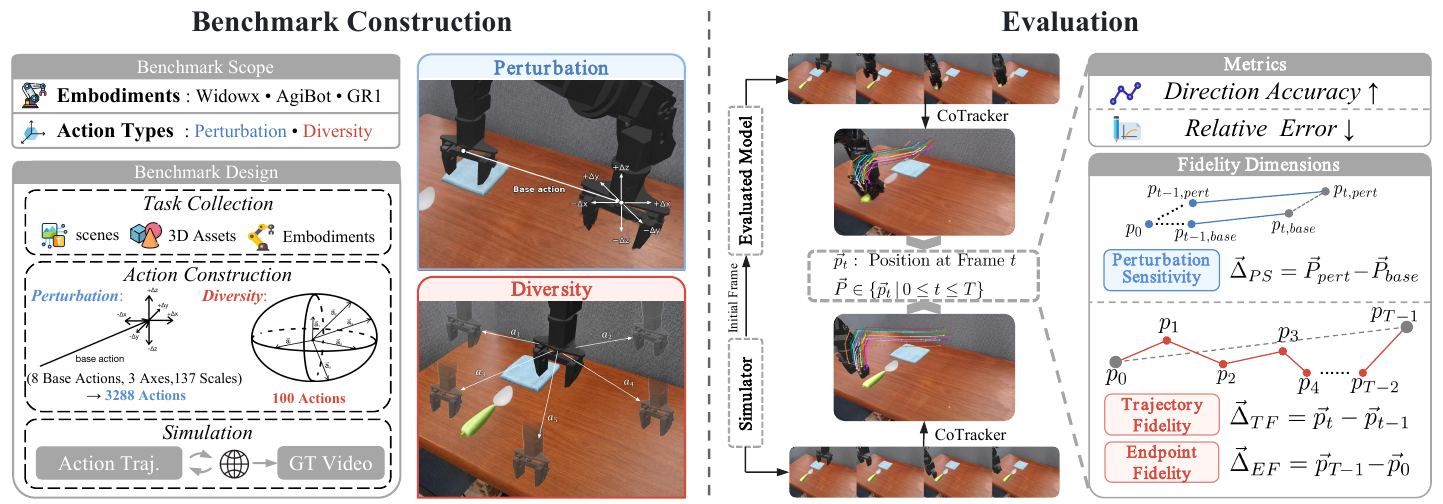}
  \caption{\textbf{Overview of \bench{}.} The benchmark constructs diverse action trajectories across three robot embodiments and evaluates action-following fidelity in terms of perturbation sensitivity(PS), trajectory fidelity(TF), and endpoint fidelity(EF).}
  \label{fig:benchmark}
\end{figure*}

\subsection{Benchmark construction}
\bench{} pairs world-model and simulator rollouts under the same initial frame and action, comparing point trajectories extracted with CoTracker~\cite{karaev2025cotracker3} (Fig.~\ref{fig:benchmark}). It covers representative manipulation tasks and initial states across WidowX, AgiBot, and GR1, with actions constructed in a unified end-effector (EE) trajectory space. For Action Perturbation, we use eight base trajectories per embodiment and add an offset \(\delta\) to one end-effector translation coordinate while keeping the other coordinates unchanged. Applying 137 perturbation offsets along each of the three axes yields 3,288 cases per embodiment. Action Diversity adds $100$ actions per embodiment: synthetic EE trajectories for WidowX and AgiBot, and real manipulation clips for GR1. Trajectories are mapped directly to WidowX commands or converted via forward and inverse kinematics for AgiBot and GR1. Simulator execution provides reference rollouts and realized EE trajectories, while model-specific adapters encode the same physical actions for world-model inference. In total, \bench{} contains $10{,}164$ paired evaluation cases.

\subsection{Evaluation settings}
\textbf{Action Perturbation.}
This setting isolates a model's response to controlled action changes by fixing the initial frame and perturbing one end-effector translation coordinate:
\(a^\delta = a^{\mathrm{base}} + \delta e_j\)
where $e_j$ denotes the unit vector along the $j$-th end-effector translation axis, $j\in\{x,y,z\}$, and $\delta$ is the perturbation magnitude.

\textbf{Action Diversity.}
This setting evaluates action-following fidelity over complete and substantially different trajectories.
From a shared initial frame, we evaluate $100$ actions per embodiment, spanning diverse directions and magnitudes.

\textbf{Rollout Generation and Trajectory Extraction.}
For each initial frame and action, the world model generates a rollout, while the simulator executes the same action from the same initial state. CoTracker extracts corresponding point trajectories from the two rollouts.
For Action Perturbation, we compare the trajectory changes induced by the base and perturbed actions; for Action Diversity, we compare the full generated and simulator trajectories.

\subsection{Action-following metrics}

Given corresponding point trajectories from generated and
simulator rollouts, we evaluate three complementary dimensions:
\textbf{Perturbation Sensitivity (PS)} compares perturbed-minus-base
trajectories across all frames;
\textbf{Trajectory Fidelity (TF)} compares frame-to-frame
displacements; and
\textbf{Endpoint Fidelity (EF)} compares initial-to-final
displacements.

Each dimension reports a direction score (D), the mean cosine
similarity between corresponding motion responses, and a
relative magnitude error (RE), the deviation of their magnitude
ratio from one. PS uses the median point-wise ratio, while
TF and EF compare aggregated motion magnitudes.
Ideal scores are $\mathrm{D}=1$ and $\mathrm{RE}=0$.

\section{Experiment}
\begin{table*}[t]
  \centering
  \scriptsize
  \setlength{\tabcolsep}{2.5pt}
  \renewcommand{\arraystretch}{1.06}
  \caption{
  \textbf{Action-following improvements and post-modulation video quality of \shortmethod{} across different world-model backbones.}
  \WidowXTag denotes the WidowX embodiment, \AgiBotTag denotes the AgiBot embodiment, and \GROneTag denotes the GR1 embodiment. In the video-quality columns, the main value reports the metric score after integrating \method{}, while the lower-right subscript reports the relative improvement $\Delta_{\mathrm{rel}}$ (\%). All remaining entries directly report $\Delta_{\mathrm{rel}}$ (\%). Relative improvement denotes an increase for PSNR, SSIM, direction metrics, R-Bench~\cite{deng2026rethinking}, and Proxy-AFS, and a reduction for LPIPS and error metrics. Each average row reports the arithmetic mean within the corresponding embodiment block.
  }
  \resizebox{0.97\textwidth}{!}{%
  \begin{tabular}{@{}lccc@{\hspace{6pt}}cccccccc@{}}
  \toprule

  Backbone &
  \multicolumn{3}{c}{Video Quality} &
  \multicolumn{2}{c}{
    \shortstack{
      Perturbation Sensitivity\\
      $\Delta_{\mathrm{rel}}$ (\%) $\uparrow$
    }
  } &
  \multicolumn{2}{c}{
    \shortstack{
      Trajectory Fidelity\\
      $\Delta_{\mathrm{rel}}$ (\%) $\uparrow$
    }
  } &
  \multicolumn{2}{c}{
    \shortstack{
      Endpoint Fidelity\\
      $\Delta_{\mathrm{rel}}$ (\%) $\uparrow$
    }
  } &
  \multicolumn{2}{c}{
    \shortstack{
      External Evaluation\\
      $\Delta_{\mathrm{rel}}$ (\%) $\uparrow$
    }
  } \\

  \cmidrule(lr){2-4}
  \cmidrule(lr){5-6}
  \cmidrule(lr){7-8}
  \cmidrule(lr){9-10}
  \cmidrule(lr){11-12}

  &
  PSNR$\uparrow$ &
  SSIM$\uparrow$ &
  LPIPS$\downarrow$ &
  Dir. &
  Err. &
  Dir. &
  Err. &
  Dir. &
  Err. &
  R-B. &
  P-AFS \\

  \midrule

  Cosmos~2.5\WidowXTag
  & $25.280_{\scriptscriptstyle 1.161\%}$
  & $0.777_{\scriptscriptstyle 0.428\%}$
  & $0.223_{\scriptscriptstyle 1.854\%}$
  & $2.020$
  & $0.831$
  & $0.000$
  & $25.165$
  & $0.642$
  & $13.083$
  & $0.100$
  & $6.544$ \\

  Cosmos~3\WidowXTag
  & $22.575_{\scriptscriptstyle 0.184\%}$
  & $0.815_{\scriptscriptstyle 0.004\%}$
  & $0.126_{\scriptscriptstyle 0.012\%}$
  & $5.816$
  & $2.065$
  & $0.073$
  & $0.000$
  & $0.005$
  & $0.000$
  & $0.200$
  & $1.448$ \\

  IRASim\WidowXTag
  & $21.781_{\scriptscriptstyle 0.118\%}$
  & $0.684_{\scriptscriptstyle 0.043\%}$
  & $0.338_{\scriptscriptstyle 0.221\%}$
  & $12.028$
  & $16.503$
  & $101.138$
  & $0.077$
  & $33.111$
  & $0.045$
  & $0.600$
  & $8.200$ \\

  WorldGym\WidowXTag
  & $23.167_{\scriptscriptstyle 2.930\%}$
  & $0.837_{\scriptscriptstyle 0.362\%}$
  & $0.285_{\scriptscriptstyle 0.541\%}$
  & $6.334$
  & $8.429$
  & $0.397$
  & $1.108$
  & $0.025$
  & $0.000$
  & $2.300$
  & $18.905$ \\

  ORV\WidowXTag
  & $23.177_{\scriptscriptstyle 6.648\%}$
  & $0.848_{\scriptscriptstyle 0.569\%}$
  & $0.311_{\scriptscriptstyle 0.217\%}$
  & $106.122$
  & $60.029$
  & $43.846$
  & $0.025$
  & $135.387$
  & $0.101$
  & $0.700$
  & $1.489$ \\

  \cmidrule(lr){1-12}
  \rowcolor{avgrow}
  \textbf{Average}\WidowXTag
  & $\mathbf{23.196}_{\scriptscriptstyle 2.208\%}$
  & $\mathbf{0.792}_{\scriptscriptstyle 0.281\%}$
  & $\mathbf{0.257}_{\scriptscriptstyle 0.569\%}$
  & $\mathbf{26.464}$
  & $\mathbf{17.571}$
  & $\mathbf{29.091}$
  & $\mathbf{5.275}$
  & $\mathbf{33.834}$
  & $\mathbf{2.646}$
  & $\mathbf{0.780}$
  & $\mathbf{7.317}$ \\

  \midrule

  DreamDojo\AgiBotTag
  & $22.535_{\scriptscriptstyle 1.344\%}$
  & $0.803_{\scriptscriptstyle 0.479\%}$
  & $0.151_{\scriptscriptstyle 4.853\%}$
  & $9.858$
  & $63.033$
  & $0.000$
  & $15.204$
  & $3.389$
  & $23.454$
  & $5.200$
  & $0.235$ \\

  OSCAR\AgiBotTag
  & $25.030_{\scriptscriptstyle 61.823\%}$
  & $0.717_{\scriptscriptstyle 44.838\%}$
  & $0.082_{\scriptscriptstyle 83.709\%}$
  & $82.000$
  & $85.000$
  & $16.100$
  & $94.000$
  & $3.000$
  & $5.900$
  & $2.800$
  & $2.600$ \\

  EnerVerse\AgiBotTag
  & $24.727_{\scriptscriptstyle 0.750\%}$
  & $0.808_{\scriptscriptstyle 0.077\%}$
  & $0.135_{\scriptscriptstyle 1.522\%}$
  & $19.300$
  & $13.141$
  & $7.500$
  & $15.000$
  & $5.600$
  & $61.800$
  & $10.200$
  & $1.300$ \\

  GE-Sim\AgiBotTag
  & $25.682_{\scriptscriptstyle 0.020\%}$
  & $0.937_{\scriptscriptstyle 0.006\%}$
  & $0.083_{\scriptscriptstyle 0.221\%}$
  & $81.766$
  & $0.000$
  & $1.172$
  & $2.900$
  & $0.000$
  & $2.033$
  & $1.100$
  & $0.011$ \\

  \cmidrule(lr){1-12}
  \rowcolor{avgrow}
  \textbf{Average}\AgiBotTag
  & $\mathbf{24.494}_{\scriptscriptstyle 15.984\%}$
  & $\mathbf{0.816}_{\scriptscriptstyle 11.350\%}$
  & $\mathbf{0.113}_{\scriptscriptstyle 22.576\%}$
  & $\mathbf{48.231}$
  & $\mathbf{40.293}$
  & $\mathbf{6.193}$
  & $\mathbf{31.776}$
  & $\mathbf{2.997}$
  & $\mathbf{23.297}$
  & $\mathbf{4.825}$
  & $\mathbf{1.037}$ \\

  \midrule

  DreamDojo~2B\GROneTag
  & $18.732_{\scriptscriptstyle 18.988\%}$
  & $0.658_{\scriptscriptstyle 5.451\%}$
  & $0.445_{\scriptscriptstyle 3.861\%}$
  & $20.974$
  & $1.703$
  & $0.000$
  & $83.622$
  & $0.861$
  & $0.000$
  & $28.500$
  & $5.100$ \\

  DreamDojo~14B\GROneTag
  & $22.532_{\scriptscriptstyle 0.000\%}$
  & $0.870_{\scriptscriptstyle 0.000\%}$
  & $0.191_{\scriptscriptstyle 0.000\%}$
  & $0.000$
  & $89.000$
  & $0.400$
  & $0.000$
  & $0.800$
  & $0.000$
  & $10.300$
  & $1.300$ \\

  \cmidrule(lr){1-12}
  \rowcolor{avgrow}
  \textbf{Average}\GROneTag
  & $\mathbf{20.632}_{\scriptscriptstyle 9.494\%}$
  & $\mathbf{0.764}_{\scriptscriptstyle 2.725\%}$
  & $\mathbf{0.318}_{\scriptscriptstyle 1.930\%}$
  & $\mathbf{10.487}$
  & $\mathbf{45.352}$
  & $\mathbf{0.200}$
  & $\mathbf{41.811}$
  & $\mathbf{0.830}$
  & $\mathbf{0.000}$
  & $\mathbf{19.400}$
  & $\mathbf{3.200}$ \\

  \bottomrule
  \end{tabular}%
  }
  \label{tab:main_delta}
\end{table*}

\begin{table}[t]
  \centering
  \scriptsize
  \setlength{\tabcolsep}{2.2pt}
  \renewcommand{\arraystretch}{1.08}
  \caption{Representative baseline action-following results for the three embodiments.}
  \resizebox{\columnwidth}{!}{%
  \begin{tabular}{@{}lcccccc@{}}
  \toprule
  Backbone
  & \multicolumn{2}{c}{Perturbation Sensitivity}
  & \multicolumn{2}{c}{Trajectory Fidelity}
  & \multicolumn{2}{c}{Endpoint Fidelity} \\
  \cmidrule(lr){2-3}
  \cmidrule(lr){4-5}
  \cmidrule(lr){6-7}
  & Dir.$\uparrow$
  & Err.$\downarrow$
  & Dir.$\uparrow$
  & Err.$\downarrow$
  & Dir.$\uparrow$
  & Err.$\downarrow$ \\
  \midrule

  Cosmos~3\WidowXTag 
  & $0.475$ 
  & $0.420$ 
  & $0.959$ 
  & $0.385$ 
  & $0.994$ 
  & $0.391$ \\

  \midrule

  GE-Sim\AgiBotTag
  & $0.030$
  & $0.190$
  & $0.172$
  & $0.862$
  & $0.409$
  & $0.855$ \\

  \midrule

  DreamDojo~14B\GROneTag
  & $0.247$
  & $0.427$
  & $0.760$
  & $0.204$
  & $0.920$
  & $0.269$ \\

  \bottomrule
  \end{tabular}%
  }
  \label{tab:main_baseline}
\end{table}

\subsection{Experiment setup}
\paragraph{Training data.}
We construct the training set from both robot-centric and general video data. The robot-centric subset consists of AgiBot World~\cite{bu2025agibot}, BridgeData~\cite{walke2023bridgedata}, DROID~\cite{khazatsky2024droid}, GR1~\cite{gao2026dreamdojo}. To preserve the general video-generation capability of the pretrained world model, we additionally incorporate the robot-agnostic Kinetics-700~\cite{carreira2019short} and Something-Something V2 datasets~\cite{goyal2017something}. For each dataset, we uniformly sample 1,000 episodes, with each episode represented as a 13-frame video clip, resulting in 6,000 training clips in total.

\paragraph{Models and evaluation datasets.}
We evaluate \method{} on \bench{} across three robotic embodiments and nine upstream world models~\cite{nvidia2025worldsimulationvideofoundation,nvidia2026cosmos3,zhu2025irasim,gao2026dreamdojo,quevedo2025worldgym,yang2025orv4doccupancycentricrobot,wu2026oscaromniembodimentactionconditionedworld,jiang2025enerverseacenvisioningembodiedenvironments,liao2025genieenvisionerunifiedworld}. 

\paragraph{Evaluation metrics.} 
We report three groups of complementary metrics. Video quality is evaluated using PSNR, SSIM, and LPIPS. For local action consistency, we introduce Proxy-AFS. Given paired reference and generated rollouts, RAFT~\cite{teed2020raft} estimates their adjacent-frame flow fields, $\mathbf{F}^{\rm ref}_t$ and $\mathbf{F}^{\rm gen}_t$, while SAM~3~\cite{carion2025sam}, prompted with ``robot arm,'' segments and tracks the corresponding robot regions. Let $\Omega_t$ be the union of the two region masks after removing pixels whose flow magnitude in either rollout is below $\tau=0.5$ pixels per frame. We define
\begin{equation}
\mathrm{P\text{-}AFS}
=\frac{1}{T-1}\sum_{t=0}^{T-2}
\frac{1}{|\Omega_t|}\sum_{\mathbf{p}\in\Omega_t}
\cos\!\left(\mathbf{F}^{\rm ref}_t(\mathbf{p}),
\mathbf{F}^{\rm gen}_t(\mathbf{p})\right).
\label{eq:proxy-afs}
\end{equation}
The reported score is further averaged over all rollout pairs; a higher value indicates that the generated robot motion is more consistent with the reference. Action-following fidelity is assessed using the six metrics provided by \bench{} together with the external R-Bench metric~\cite{deng2026rethinking}. We select a backbone-specific modulation parameter using a held-out validation set and keep it fixed across all evaluation metrics for that backbone. 

\subsection{Experiment results}
\paragraph{\method{} generalizes across embodiments and models without compromising video quality.}
As shown in Tab.~\ref{tab:main_delta}, a single once-trained \method{} module generalizes across WidowX, AgiBot, and GR1 and can be directly integrated into backbones with different architectures, scales, and conditioning interfaces. It improves action-following fidelity across most evaluated settings: on WidowX, IRASim and WorldGym improve PS-D by $12.0\%$ and $6.3\%$, respectively; on AgiBot, OSCAR increases PS-D by $82.0\%$ and reduces TF-RE by $94.0\%$; and on GR1, DreamDojo~14B reduces PS-RE by $89.0\%$. These gains do not come at the expense of video quality. For example, OSCAR simultaneously improves PSNR and SSIM by $61.8\%$ and $44.8\%$, respectively, while reducing LPIPS by $83.7\%$.
\begin{figure}[!t]
  \centering
  \includegraphics[width=0.94\linewidth]{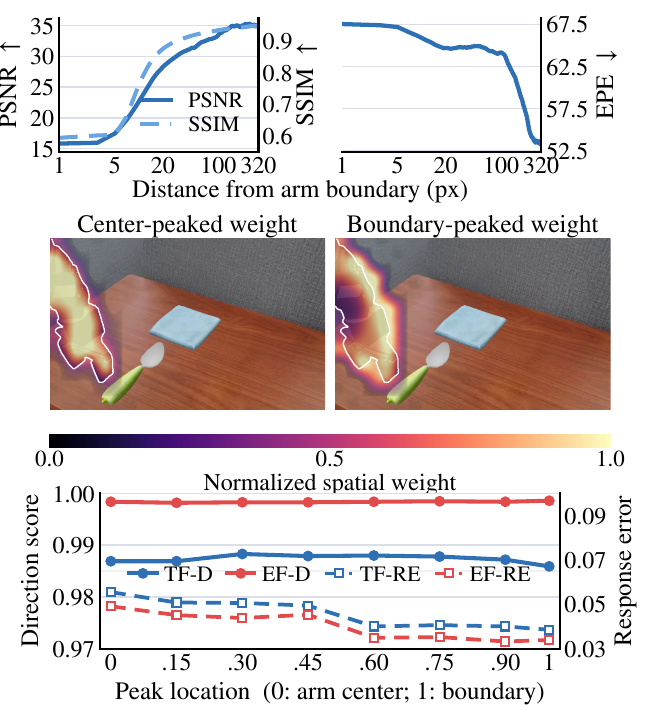}
  \caption{\textbf{Where should action refinement be applied?} Top: Local video quality versus distance from the arm boundary over 100 BridgeData V2 episodes~\cite{walke2023bridgedata}. Middle: Center- and boundary-peaked weight maps. Bottom: Action-following performance as the peak shifts from the arm center ($0$) to its boundary ($1$).}
  \label{fig:where}
\end{figure}

\begin{figure}[!t]
  \centering
  \includegraphics[width=0.9\linewidth]{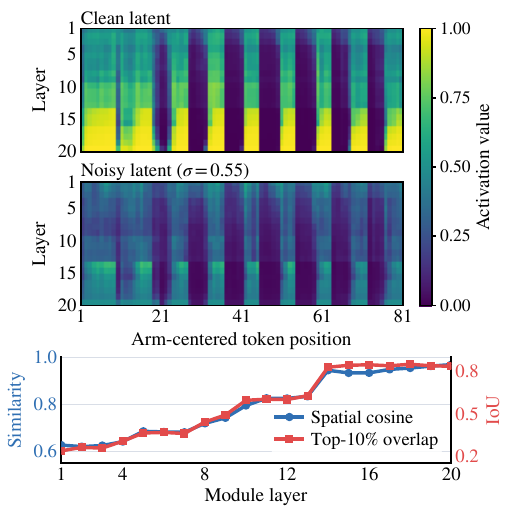}
  \caption{\textbf{Clean and noisy latent activations across module depth.} Top: heatmaps compare the clean latent $z_0$ and its paired noisy latent $z_\sigma$ at $\sigma=0.55$ over the same region, using a shared $[0,1]$ scale. Bottom: the plot measures layer-wise agreement over all $4,800$ spatiotemporal tokens.}
  \label{fig:noise-interpretability}
\end{figure}

\paragraph{\shortbench{} reveals weak perturbation sensitivity.}
While \bench{} evaluates nine upstream world models across three embodiments, Tab.~\ref{tab:main_baseline} reports one representative baseline per embodiment. Cosmos~3 achieves strong directional alignment in trajectory and endpoint following, with TF-D and EF-D scores of $0.959$ and $0.994$, respectively, yet reaches only $0.475$ PS-D with a PS-RE of $0.420$. Similarly, DreamDojo~14B attains $0.920$ EF-D but only $0.247$ PS-D. These results show that strong trajectory and endpoint directional agreement does not guarantee faithful responses to fine-grained action perturbations, highlighting the need to explicitly evaluate how well world models capture action-induced changes.

\begin{figure*}[!t]
  \centering
  \includegraphics[width=\textwidth]{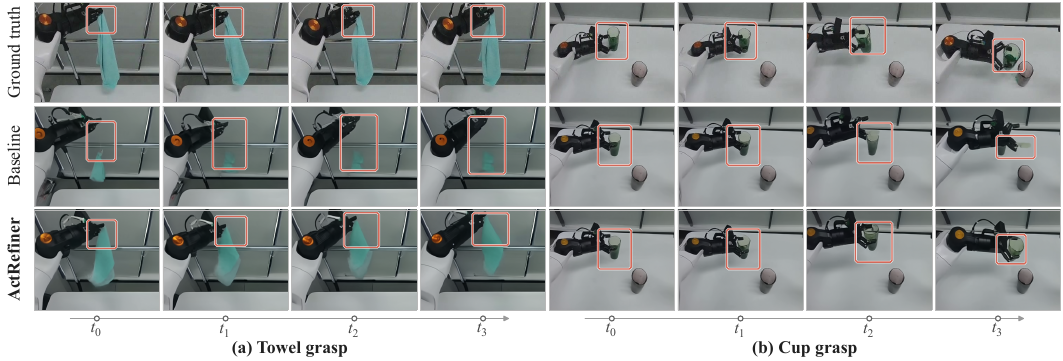}
  \caption{\textbf{More faithful prediction of manipulated-object states.}
  Rows show ground truth, baseline, and ActRefiner predictions
  from top to bottom. Highlighted regions illustrate improved
  fidelity of object states and gripper--object interactions.}
  \label{fig:manipulation-outcomes}
\end{figure*}

\subsection{Ablation study}
To understand how our method improves action following, we isolate two factors: where action conditioning should be emphasized, whether its gains persist across action-injection interfaces.

\paragraph{Refinement should target interaction boundaries.} Fig.~\ref{fig:where} identifies the arm boundary as the dominant error region: from the $1$-pixel to the $319$-pixel band, PSNR increases from $15.8$ to $34.8$\,dB, while flow EPE decreases from $67.5$ to $53.3$. Accordingly, moving the refinement peak from the arm center to its boundary reduces TF-RE from $0.0555$ to $0.0385$ and EF-RE from $0.0491$ to $0.0339$, an average relative improvement of $30.8\%$.

\paragraph{Spatial alignment matters across injection interfaces.}
Tab.~\ref{tab:ablation} evaluates \method{} across AdaLN and CFG injection. Unlike the GT hard mask restricted to the manipulator, \method{} employs boundary-aware soft support that extends to surrounding interaction regions, including nearby manipulated objects. This support achieves lower PS-RE under AdaLN ($0.174$ vs.\ $0.303$) and higher PS-D under CFG ($0.812$ vs.\ $0.774$) than GT. Moreover, \method{} outperforms uniform modulation in PS-D under both AdaLN ($0.796$ vs.\ $0.644$) and CFG ($0.812$ vs.\ $0.766$). Both Shift and Random underperform \method{} on all six metrics under both interfaces; under CFG, PS-D drops from $0.812$ to $0.488$ with Shift and $0.565$ with Random. These results demonstrate that the predicted support identifies effective regions for action refinement across injection interfaces.

\begin{table}[t]
\centering
\setlength{\tabcolsep}{3.2pt}
\renewcommand{\arraystretch}{1.06}
\caption{\textbf{Action-following gains across spatial supports and injection interfaces.} Zero denotes no spatial modulation; Uniform applies equal modulation over the spatial field; GT directly uses the binary arm mask without spatial smoothing, while \method{} employs its predicted continuous arm-support map. Shift cyclically translates \method{}'s predicted support map by preset spatial offsets, preserving its value distribution while disrupting its alignment with the visual scene. Random applies modulation to randomly selected spatial tokens. }
\resizebox{\columnwidth}{!}{%
\begin{tabular}{@{}llcccccc@{}}
\toprule
Mask & Inj. & \multicolumn{2}{c}{\shortstack{Perturbation Sensitivity}} & \multicolumn{2}{c}{\shortstack{Trajectory Fidelity}} & \multicolumn{2}{c}{\shortstack{Endpoint Fidelity}} \\
\cmidrule(lr){3-4}
\cmidrule(lr){5-6}
\cmidrule(lr){7-8}
& & Dir.$\uparrow$ & Err.$\downarrow$ & Dir.$\uparrow$ & Err.$\downarrow$ & Dir.$\uparrow$ & Err.$\downarrow$ \\
\midrule
Zero Mask & -- & $0.777$ & $0.289$ & $0.983$ & $0.025$ & $0.996$ & $0.019$ \\
\midrule
Uniform & AdaLN & $0.644$ & $0.554$ & $0.937$ & $0.210$ & $0.978$ & $0.199$ \\
GT & AdaLN & $0.800$ & $0.303$ & $0.986$ & $0.017$ & $\mathbf{0.999}$ & $0.019$ \\
\textbf{\method{}} & AdaLN & $0.796$ & $\mathbf{0.174}$ & $0.984$ & $0.005$ & $\mathbf{0.999}$ & $0.008$ \\
Random & AdaLN & $0.741$ & $0.598$ & $0.982$ & $0.040$ & $0.992$ & $0.035$ \\
Shift & AdaLN & $0.661$ & $0.443$ & $0.980$ & $0.037$ & $0.988$ & $0.025$ \\
\midrule
Uniform & CFG & $0.766$ & $0.257$ & $0.980$ & $0.019$ & $0.998$ & $0.014$ \\
GT & CFG & $0.774$ & $0.262$ & $\mathbf{0.987}$ & $\mathbf{0.001}$ & $\mathbf{0.999}$ & $\mathbf{0.005}$ \\
\textbf{\method{}} & CFG & $\mathbf{0.812}$ & $0.248$ & $0.983$ & $0.017$ & $0.998$ & $0.015$ \\
Random & CFG & $0.565$ & $0.746$ & $0.898$ & $0.041$ & $0.954$ & $0.070$ \\
Shift & CFG & $0.488$ & $0.888$ & $0.951$ & $0.031$ & $0.971$ & $0.057$ \\
\bottomrule
\end{tabular}
}
\label{tab:ablation}
\end{table}



\subsection{Interpretability: recovering actor structure from noisy latents}
We test whether the \method{} can recover manipulator structure from noisy latents. A held-out Bridge video is encoded by the Wan2.1 VAE~\cite{wan2025wan}, and we construct a paired noisy latent at $\sigma=0.55$. At each layer, the same final normalization and arm head produce $R_{\ell,k}\in[0,1]$ without per-layer normalization. Fig.~\ref{fig:noise-interpretability} visualizes an arm-centered $9\times9$ neighborhood and compares all four latent times by spatially centering and concatenating their $4{,}800$ token scores. Although noise suppresses early-layer magnitudes, clean and noisy activations retain similar spatial patterns: their cosine similarity increases from $0.627$ to $0.968$, while top-$10\%$ activation IoU rises from $0.237$ to $0.836$. Agreement in both the dense pattern and strongest responses shows that the module progressively recovers the clean arm-support representation from noisy latents.

\section{From action following to manipulation outcomes}

\label{sec:manipulation-outcomes}
Beyond trajectory fidelity, we evaluate whether ActRefiner improves predictions of manipulated-object states and interaction outcomes.

\paragraph{Evaluation setup.}
We evaluate on AgiBot G2 in WorldOracle~\cite{duan2026worldoraclebenchmarkingactionconditionedworld}. We fine-tune OpenDW, BWM, Cosmos3, and DreamDojo~\cite{dexmal_dexbotic_base,bwmteam2026bwmlowcosthighfidelityworld,nvidia2026cosmos3,gao2026dreamdojo} on WorldOracle before evaluation; detailed configurations are provided in the supplement. We report four metrics: \textbf{Interaction Spatial Alignment (ISA)} measures how closely the predicted robot and manipulated-object positions align with the real execution; \textbf{Key Interaction Area Fidelity (KIAF)} assesses visual fidelity within the robot and manipulated-object regions; \textbf{Physical State Correctness (PSC)} evaluates whether predicted states at interaction outcome keyframes satisfy physical-state criteria annotated from real executions; and \textbf{WorldOracle-SV (SV)} is the arithmetic mean of these three scores. All scores range from 0 to 100, with higher values indicating better performance.

\paragraph{ActRefiner improves manipulation outcome prediction.}
Table~\ref{tab:manipulation-outcomes} shows that ActRefiner
improves SV across all four backbones by $0.78$--$4.34$ points.
PSC improves on three backbones, with particularly large gains
of $8.90$ and $11.26$ points for Cosmos3 and DreamDojo,
respectively, indicating more faithful prediction of physical
interaction outcomes. ISA also improves consistently across
all four models, although small trade-offs remain:
BWM's PSC decreases by $0.29$ points, and Cosmos3's KIAF
decreases by $0.49$ points.
Figure~\ref{fig:manipulation-outcomes} shows improved fidelity in interaction regions, with predictions more closely matching real executions.

\begin{table}[t]
  \centering
  \footnotesize
  \setlength{\tabcolsep}{0.8pt}
  \renewcommand{\arraystretch}{1.15}
  \caption{\textbf{Manipulation outcome evaluation on WorldOracle.}
  All backbones are fine-tuned on WorldOracle and evaluated
  using single-view open-loop predictions on AgiBot G2.
  Colored right subscripts show absolute changes from baseline.}
  \label{tab:manipulation-outcomes}

  \resizebox{\columnwidth}{!}{%
  \begin{tabular}{@{}ll@{\hspace{4pt}}*{4}{c<{\hspace{2.2em}}}@{}}
    \toprule
    Backbone & Setting
    & ISA$\uparrow$
    & KIAF$\uparrow$
    & PSC$\uparrow$
    & SV$\uparrow$ \\
    \midrule
    OpenDW
      & Baseline
      & 11.85 & 13.36 & 40.25 & 21.82 \\
    \rowcolor{actrow}
      & +ActRefiner
      & \scoregain{13.21}{1.36}
      & \scoregain{13.44}{0.08}
      & \scoregain{41.61}{1.36}
      & \scoregain{22.75}{0.93} \\
    \midrule
    BWM
      & Baseline
      & 20.98 & 27.50 & 47.87 & 32.12 \\
    \rowcolor{actrow}
      & +ActRefiner
      & \scoregain{21.89}{0.91}
      & \scoregain{29.22}{1.72}
      & \scoreloss{47.58}{0.29}
      & \scoregain{32.90}{0.78} \\
    \midrule
    Cosmos3
      & Baseline
      & 31.80 & 23.63 & 44.10 & 33.18 \\
    \rowcolor{actrow}
      & +ActRefiner
      & \scoregain{32.78}{0.98}
      & \scoreloss{23.14}{0.49}
      & \scoregain{53.00}{8.90}
      & \scoregain{36.30}{3.12} \\
    \midrule
    DreamDojo
      & Baseline
      & 30.26 & 19.41 & 34.85 & 28.17 \\
    \rowcolor{actrow}
      & +ActRefiner
      & \scoregain{31.45}{1.19}
      & \scoregain{19.96}{0.55}
      & \scoregain{46.11}{11.26}
      & \scoregain{32.51}{4.34} \\
    \bottomrule
  \end{tabular}%
  }
\end{table}

\begin{figure*}[!t]
  \centering
  \includegraphics[width=0.5\textwidth]{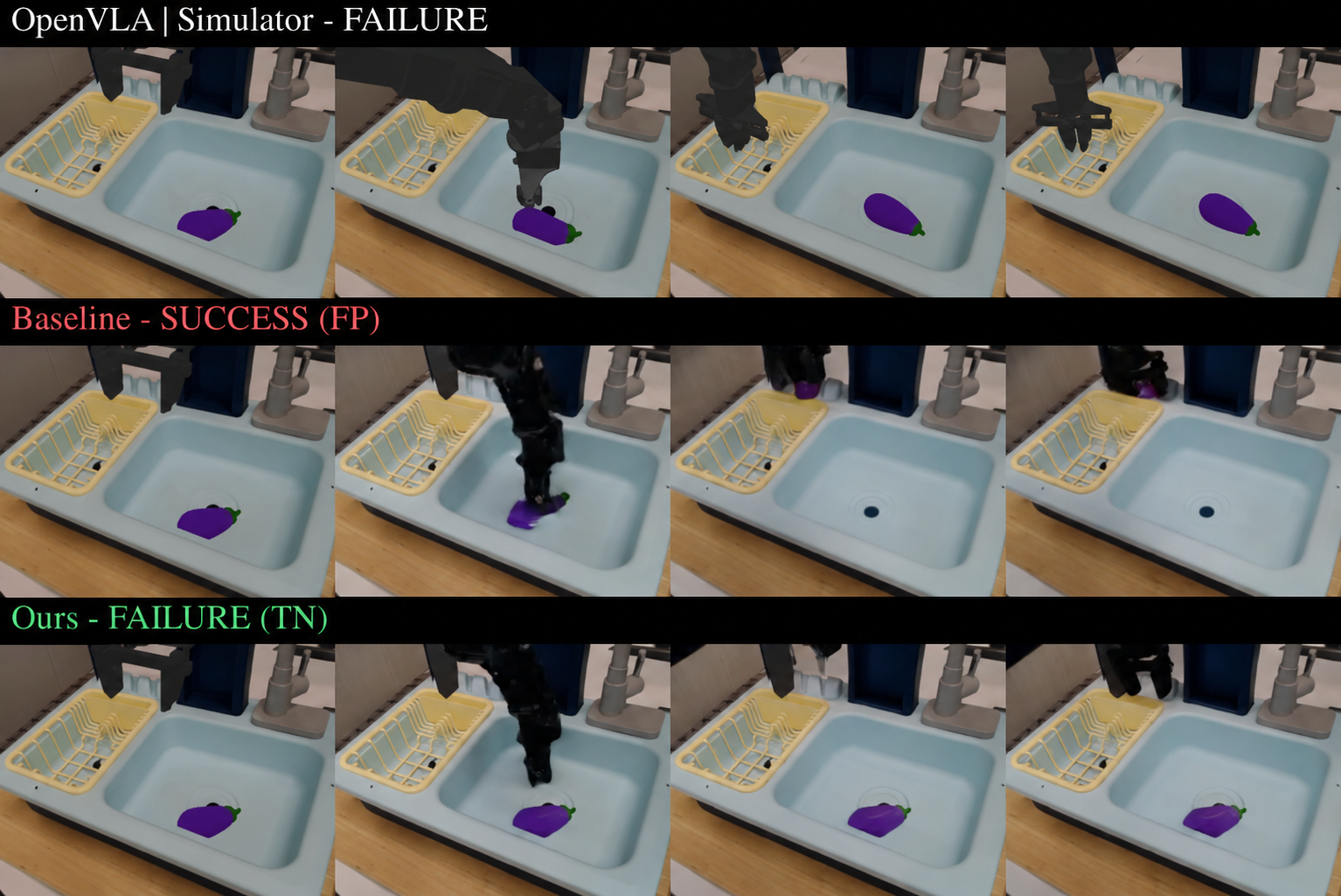}%
  \includegraphics[width=0.5\textwidth]{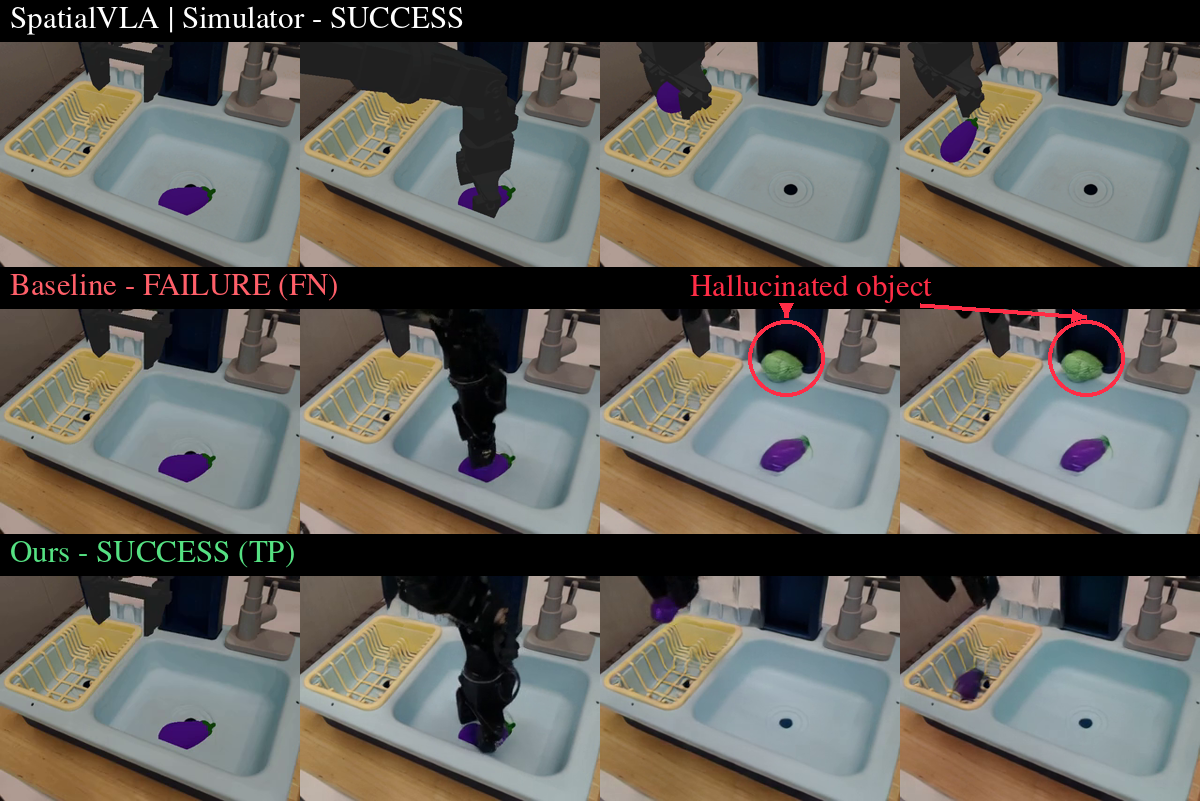}
  \caption{\textbf{ActRefiner mitigates object hallucination.} Panels compare the reference (top), baseline (middle), and \method{} (bottom).}
  \label{fig:vla-outcome-cases}
\end{figure*}

\section{Downstream and generalization: more faithful VLA outcome prediction}
World models enable low-cost VLA evaluation but can overestimate performance by hallucinating success. We test whether improved action following yields more faithful VLA outcome predictions.
\paragraph{Setup.}
We evaluate on SimplerEnv with a WidowX arm and four Bridge-style tasks (spoon-to-towel, carrot-to-plate, eggplant-to-basket, and green-on-yellow stacking). We evaluate two VLAs, OpenVLA-7B~\cite{kim2024openvla} and SpatialVLA-4B~\cite{qu2025spatialvla}. We collect 400 simulator episodes with actions and instructions. Cosmos~2.5 and Cosmos~3-Nano generate paired rollouts from identical initial frames and actions, using the baseline or \method{}-equipped model.
\paragraph{Judge calibration and metrics.}
A frozen Gemini-3-Pro judge~\cite{googledeepmind2026gemini3pro} labels success from instructions and videos. Validated against environment predicates on 800 simulator episodes, it achieves $91.4\%$ accuracy. The same judge scores simulator and generated videos, using simulator judgments as paired references. We report \method{}'s relative changes from baseline in \textbf{F1}$\uparrow$, \textbf{Hallucination}$\downarrow$, and \textbf{Balanced accuracy}$\uparrow$. Hallucination denotes the FP rate on simulator failures; positive Hallucination entries denote reductions.

\begin{figure}[t]
  \centering
  \includegraphics[width=\linewidth]{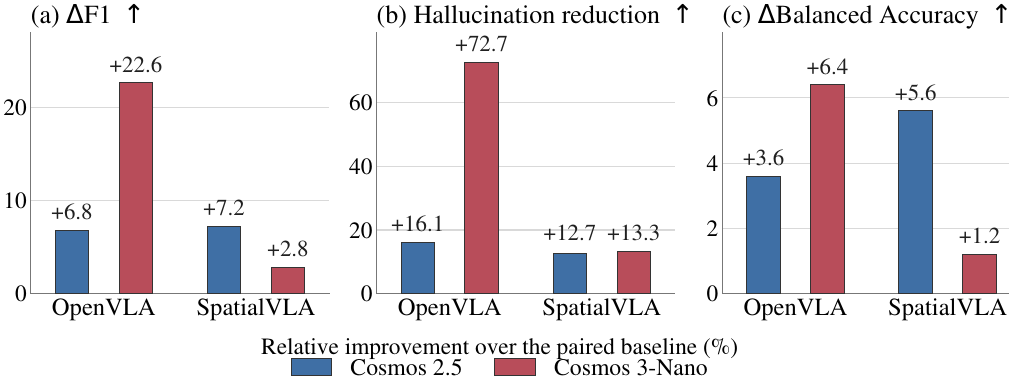}
  \caption{\textbf{Improved VLA outcome-prediction fidelity.}
  Relative changes against the paired baseline under the frozen VLM judge.
  Hallucination reduction is positive when the false-positive rate decreases.
  Each VLA--world-model pair uses one complete plugin configuration.}
  \label{fig:vla-downstream}
\end{figure}

\paragraph{Results.}
Across all four VLA--world-model pairs in Fig.~\ref{fig:vla-downstream}, \method{} improves F1 and Balanced accuracy while reducing Hallucination, indicating better outcome discrimination with less optimistic bias. OpenVLA benefits most from Cosmos~3-Nano, achieving a $22.6\%$ F1 gain, a $72.7\%$ Hallucination reduction, and a $6.4\%$ Balanced-accuracy gain. SpatialVLA shows a different pattern: Cosmos~2.5 yields stronger F1 and Balanced-accuracy gains, while both backbones reduce Hallucination similarly. Thus, the improvement generalizes across policies and backbones, although its magnitude depends on their pairing.

\paragraph{Outcome correction and object-hallucination.}
Fig.~\ref{fig:vla-outcome-cases} complements the quantitative results with two paired examples. Under identical initial observations and actions, \method{} corrects a baseline false positive to a true negative and a false negative to a true positive. In the latter case, the baseline also introduces an unsupported object.

\section{Related Work}

\subsection{Video Generative Models}
Video generation has evolved from adversarial and autoregressive approaches~\cite{yan2021videogpt} to more scalable diffusion models~\cite{ho2022video,singer2022make,blattmann2023align}. Following DiT~\cite{peebles2023scalable}, spatiotemporal Transformer backbones underpin many action-conditioned world models~\cite{ma2024latte,yang2025cogvideox,kong2024hunyuanvideo,brooks2024sora}.

\subsection{Controllable Video Generation}
Controllable generation injects global conditions through cross-attention, FiLM, or AdaLN~\cite{perez2018film,peebles2023scalable}, while spatial controls can be aligned with visual tokens~\cite{zhang2023adding,wang2024motionctrl,tan2025ominicontrol,tan2026ominicontrol2, li2026cameras}. Action-conditioned world models instead map spatially unregistered actions to localized effects~\cite{yang2024unisim,agarwal2025cosmos,zhu2025irasim}. Existing conditioning methods leave this influence spatially implicit~\cite{rigter2024avid,wang2025learning}; \method{} predicts token-wise action-relevant support while preserving native conditioning.

\subsection{Action Following Evaluation}
Standard video metrics assess visual quality~\cite{unterthiner2018towards,huang2024vbench}, while physics benchmarks assess plausibility~\cite{motamed2026generative,li2026worldmodelbench}; neither directly measures action-consistent counterfactual prediction. Task-level metrics conflate model and policy performance~\cite{yang2024unisim,agarwal2025cosmos,qin2024worldsimbench}, whereas existing control metrics assume spatially aligned signals~\cite{he2024cameractrl,doersch2022tap,karaev2025cotracker3}. Unlike reference-free VLM evaluation, \bench{} compares generated and simulator trajectories using continuous direction and magnitude errors.

\section{Conclusion and outlook}

We introduce \method{}, a lightweight plug-and-play module for spatially refining action-conditioning signals, and \bench{}, a trajectory-based benchmark of action-following fidelity and perturbation sensitivity. Across nine world models and three robotic embodiments, a single trained \method{} improves action following without sacrificing visual quality, enabling more faithful VLA outcome prediction and fewer false-success evaluations. Future work will extend the current manipulator-centered formulation to objects and contact regions, longer-horizon trajectories, and closed-loop planning and policy learning in real-world environments.


\FloatBarrier
{
\small
\bibliographystyle{ieeenat_fullname}
\bibliography{main}
}

\clearpage
\appendix
\setcounter{secnumdepth}{3}
\setcounter{equation}{0}
\setcounter{figure}{0}
\setcounter{table}{0}
\setcounter{algorithm}{0}
\renewcommand{\theequation}{S\arabic{equation}}
\renewcommand{\thefigure}{S\arabic{figure}}
\renewcommand{\thetable}{S\arabic{table}}
\renewcommand{\thealgorithm}{S\arabic{algorithm}}
\renewcommand{\theHequation}{supp.\arabic{equation}}
\renewcommand{\theHfigure}{supp.\arabic{figure}}
\renewcommand{\theHtable}{supp.\arabic{table}}
\renewcommand{\theHalgorithm}{supp.\arabic{algorithm}}
\raggedbottom
\setlength{\textfloatsep}{10pt plus 2pt minus 2pt}
\setlength{\floatsep}{8pt plus 2pt minus 2pt}
\setlength{\dbltextfloatsep}{8pt plus 2pt minus 2pt}
\setlength{\dblfloatsep}{6pt plus 2pt minus 2pt}
\setlength{\intextsep}{8pt plus 2pt minus 2pt}
\makeatletter
\setlength{\@fptop}{0pt}
\setlength{\@dblfptop}{0pt}
\setlength{\@fpsep}{12pt}
\setlength{\@dblfpsep}{12pt}
\makeatother
\twocolumn[{
  \centering
  \Large\textbf{Supplementary Material}\par
  \vspace{1em}
}]

\section{Training Details}

\subsection{Data Processing}

\paragraph{Training corpus and splits.}
The shared action-support predictor is trained once; VAE-specific input
heads can subsequently be adapted with this core frozen, as detailed below.
The world-model backbones and their native action encoders are not updated
when training or deploying \method{}. This statement concerns the refinement
module; the separate WorldOracle backbone fine-tuning experiment is detailed
in Sec.~\ref{sec:supp-worldoracle-finetuning}. We
use the same six-source corpus as the main paper: AgiBot World~\cite{bu2025agibot},
BridgeData~\cite{walke2023bridgedata}, DROID~\cite{khazatsky2024droid},
GR1~\cite{gao2026dreamdojo}, Kinetics-700~\cite{carreira2019short}, and
Something-Something~V2~\cite{goyal2017something}. We uniformly retain
1,000 episodes from each source and represent every episode by a 13-frame
clip, yielding 6,000 training clips.  The first four sources provide robot-support
supervision; Kinetics-700 and Something-Something~V2 are background-only and
are assigned all-zero support masks. Source episodes, rather than individual
frames, are the unit of data indexing and are never split across clips.
\begin{table}[htbp]
  \centering
  \small
  \caption{\textbf{Six-source training corpus used by the predictor protocol.}}
  \begin{tabular*}{\linewidth}{@{\extracolsep{\fill}}lrl@{}}
    \toprule
    \textbf{Dataset} & \textbf{Clips} & \textbf{Supervision} \\
    \midrule
    AgiBot World & 1,000 & Robot support \\
    BridgeData & 1,000 & Robot support \\
    DROID & 1,000 & Robot support \\
    GR1 & 1,000 & Robot support \\
    Kinetics-700 & 1,000 & Background-only \\
    Something-Something~V2 & 1,000 & Background-only \\
    \midrule
    Total & 6,000 & -- \\
    \bottomrule
  \end{tabular*}
  \label{tab:supp-predictor-data}
\end{table}

\paragraph{Frame and latent preprocessing.}
For each episode, we uniformly sample 13 RGB frames over the complete source
clip.  The same frame-index manifest is used for latent encoding and mask
extraction, preventing temporal misalignment between the two.  Frames are
mapped from uint8 RGB to $[-1,1]$ and encoded once with the frozen Wan2.1 VAE~\cite{wan2025wan}
used by Cosmos-Predict2.5.  This produces a 16-channel latent with spatial and
temporal compression factors of eight and four, respectively.  The cached
latents are stored in fp16 and promoted to fp32 when loaded; the predictor
forward pass is then evaluated under bf16 autocast.  For example, a
$13\times800\times1280$ GR1 clip yields a $16\times4\times100\times160$
latent, whereas a $13\times480\times640$ clip yields
$16\times4\times60\times80$.  No color, crop, flip, or geometric
augmentation is used.

\paragraph{Support supervision.}
We extract a binary mask $M_t$ independently from every sampled RGB frame
using SAM~3~\cite{carion2025sam} with the text prompt \texttt{robot arm} and confidence threshold
$0.3$.  Let $G_\tau$ be the pixel-frame group represented by latent time
$\tau$, and let $\Omega_{h,w}$ be the pixel region represented by token
$(h,w)$.  The continuous token target is
\begin{equation}
  y_{\tau,h,w}
  =
  \frac{1}{|\Omega_{h,w}|}
  \sum_{(u,v)\in\Omega_{h,w}}
  \max_{t\in G_\tau} M_t(u,v).
  \label{eq:supp-soft-support-target}
\end{equation}
Thus $y\in[0,1]$ records foreground occupancy instead of converting every
partially covered boundary token into a hard positive.  The first latent time
uses the first video frame; each of the remaining three latent times uses the
temporal union of a non-overlapping four-frame group.  Spatial averaging then
matches the predictor grid, e.g., $4\times50\times80$ for GR1 and
$4\times30\times40$ for Bridge and AgiBot.  Robot actions are not input
to this localization model; action conditioning remains the responsibility
of the frozen world model.

\paragraph{Flow-matching noise augmentation.}
To expose the predictor to noisy latent inputs encountered during
denoising, we augment clean VAE latents using a shifted
flow-matching schedule.
For each training sample, we independently draw
$t\sim\mathcal{U}(0,1)$ and a Gaussian noise tensor
$\epsilon\sim\mathcal{N}(0,I)$, and construct
\begin{align}
    \sigma(t) &= \frac{5t}{1+4t}, \\
    z_\sigma &= (1-\sigma(t))z_0+\sigma(t)\epsilon.
    \label{eq:supp-predictor-noise}
\end{align}
The scalar $\sigma(t)$ is broadcast over all channels and
spatiotemporal locations of the sample.
This interpolation connects the clean latent at $\sigma=0$
to pure Gaussian noise at $\sigma=1$.

Noise augmentation is applied to every training sample.
Time sampling, the shift transformation, Gaussian noise generation,
and latent interpolation are performed in fp32.
The interpolated latent is then cast to the input latent's dtype,
while $\sigma$ remains in fp32.
The same $\sigma$ is passed to the predictor and used to construct
the noise-aware support target
$P_\sigma=(1-\sigma^\gamma)P+\sigma^\gamma\pi$,
with $\gamma=1$ and $\pi=0.08$.
The support target is deterministic given $P$ and $\sigma$;
no random noise is added to it.

\subsection{Model Architecture}

\paragraph{Core predictor.}
The deployed Wan2.1 predictor contains 195,504,385 parameters. A
$1\times2\times2$ temporal--spatial PatchEmbed maps each 16-channel latent
patch to a 768-dimensional token.  Fixed two-dimensional sine--cosine
positional embeddings are added on the resulting spatial grid.  The four
latent times are processed as independent batch elements by 20 pre-norm
Transformer blocks; each block has 12 attention heads and a 2,496-dimensional
GELU MLP (MLP ratio $3.25$). This per-frame design avoids quadratic attention over the complete
spatiotemporal grid while preserving a prediction at every latent time.
After the final block, LayerNorm and a shared linear head produce one logit
$a_{\tau,h,w}$ per token, with
$P_{\theta,\tau,h,w}=\operatorname{sigmoid}(a_{\tau,h,w})$.

\paragraph{Noise conditioning.}
The scalar noise level is embedded as
\begin{equation}
  c=\operatorname{MLP}_{\sigma}
  \left(\log\!\left(\max(\sigma,10^{-4})\right)\right).
  \label{eq:supp-sigma-embedding}
\end{equation}
We repeat this 768-dimensional embedding across the four latent times.
Every Transformer block uses
AdaLN-Zero conditioning.  Its modulation MLP maps $c$ to shift, scale, and
residual-gate vectors for the attention and MLP branches.
\begin{gather}
  (\delta_1,s_1,g_1,\delta_2,s_2,g_2)
    =\operatorname{MLP}_{\ell}(c),\\
  \begin{aligned}
    x' &= x+g_1\odot\operatorname{MHA}\bigl(\\
       &\quad (1+s_1)\odot\operatorname{LN}(x)+\delta_1\bigr),
  \end{aligned}\\
  \begin{aligned}
    x^{+} &= x'+g_2\odot\operatorname{MLP}\bigl(\\
          &\quad (1+s_2)\odot\operatorname{LN}(x')+\delta_2\bigr).
  \end{aligned}
  \label{eq:supp-predictor-adaln}
\end{gather}
The last linear layer of each modulation MLP is initialized to zero.  The
full support predictor for Wan2.1 latents, including PatchEmbed, Transformer
trunk, noise embedding,
and output head, is trained jointly from random initialization.

\paragraph{VAE-specific input heads.}
Different world models expose latents with different channel counts and
compression factors. The nine upstream backbones are Cosmos-Predict2.5~\cite{nvidia2025worldsimulationvideofoundation},
Cosmos~3~\cite{nvidia2026cosmos3}, IRASim~\cite{zhu2025irasim},
WorldGym~\cite{quevedo2025worldgym}, ORV~\cite{yang2025orv4doccupancycentricrobot},
DreamDojo~\cite{gao2026dreamdojo}, OSCAR~\cite{wu2026oscaromniembodimentactionconditionedworld},
EnerVerse~\cite{jiang2025enerverseacenvisioningembodiedenvironments}, and
GE-Sim~\cite{liao2025genieenvisionerunifiedworld}. Table~\ref{tab:supp-vae-heads}
enumerates the VAE route for every one of these backbones (the three DreamDojo
evaluation rows share the same Wan2.1 route). We retain one
shared 768-dimensional token space and train a small input head whenever the
support predictor consumes the backbone latent.  Here, \emph{input head}
denotes the encoder-specific PatchEmbed and, when required, its temporal
adapter; it does not denote the final one-logit arm-support prediction head.
Wan2.2 latents have 48 channels and $16\times$ spatial compression, so their
head uses a $1\times1$ spatial patch. SDXL and SD-KL latents have four channels,
and SD3 latents have 16 channels; all three have $8\times$ spatial compression
and use a $2\times2$ patch. CogVideoX latents used by ORV likewise use a $2\times2$
patch. These choices give every latent-predictor route the same effective
$16\times$ token-grid resolution expected by the shared trunk.

SDXL, SD3, and SD-KL encode all 13 video frames independently. Their input heads
therefore include a learnable temporal adapter from 13 token frames to four:
the first output retains frame 0 and the remaining outputs pool frames
$1$--$4$, $5$--$8$, and $9$--$12$. A depthwise temporal convolution with
kernel size three is applied before pooling and a 768-dimensional linear
projection after pooling; both are identity-initialized. Wan2.2 and CogVideoX
already produce four latent times and require no temporal adapter.

\paragraph{Frozen-trunk head transfer.}
The once-trained component is the shared support-prediction core. Input-head
adaptation does not retrain this core or any world-model backbone.
For every target VAE whose latent enters the predictor, we initialize a model
from the selected Wan2.1 core checkpoint and freshly initialize only the
target input head. We then freeze
the original Wan2.1 PatchEmbed, all 20 Transformer blocks, the noise-level
embedding, final LayerNorm, and shared arm-support prediction head. The only
optimized parameters are the target PatchEmbed and, for SDXL, SD3, and SD-KL, the
target temporal adapter. Table~\ref{tab:supp-vae-heads} lists the exact heads and
trainable parameter counts.

\begin{table*}[t]
  \centering
  \small
  \setlength{\tabcolsep}{4.2pt}
  \renewcommand{\arraystretch}{1.12}
  \caption{\textbf{VAE routes for all nine upstream models.}
  ``Time map'' is the number of input latent times mapped to the four temporal
  groups consumed by the trunk.  For the transferred routes, trainable counts
  include PatchEmbed and, for the $13{\to}4$ paths, the temporal adapter;
  the Wan2.1 row is the fully trained core.}
  \begin{tabular*}{\linewidth}{@{\extracolsep{\fill}}llcccr@{}}
    \toprule
    \textbf{VAE route} & \textbf{Main-experiment backbone(s)} & \textbf{Channels}
      & \textbf{Patch} & \textbf{Time map} & \textbf{Trainable} \\
    \midrule
    Wan2.1 & Cosmos~2.5; DreamDojo; OSCAR; GE-Sim & 16 & $2{\times}2$ & $4{\to}4$ & 195,504,385 \\
    Wan2.2 & Cosmos~3 & 48 & $1{\times}1$ & $4{\to}4$ & 36,864 \\
    SDXL & IRASim & 4 & $2{\times}2$ & $13{\to}4$ & 604,416 \\
    SD3 & WorldGym & 16 & $2{\times}2$ & $13{\to}4$ & 641,280 \\
    CogVideoX & ORV & 16 & $2{\times}2$ & $4{\to}4$ & 49,152 \\
    SD-KL & EnerVerse & 4 & $2{\times}2$ & $13{\to}4$ & 604,416 \\
    \bottomrule
  \end{tabular*}
  \label{tab:supp-vae-heads}
\end{table*}

\subsection{Training Parameters}

\paragraph{Compute and software environment.}
Predictor training uses NVIDIA A100-SXM4 GPUs with 80\,GB memory,
PyTorch~2.7.1, CUDA~12.8, bf16 autocast, and TF32.
Multi-GPU runs use DistributedDataParallel with NCCL.

\begin{table*}[t]
  \centering
  \small
  \setlength{\tabcolsep}{7pt}
  \renewcommand{\arraystretch}{1.10}
  \captionsetup{width=0.68\linewidth}
  \caption{\textbf{Optimization and system settings for the Wan2.1 core predictor.}}
  \begin{tabular*}{0.68\linewidth}{@{\extracolsep{\fill}}ll@{}}
    \toprule
    \textbf{Setting} & \textbf{Value} \\
    \midrule
    Optimizer & AdamW, $\beta=(0.9,0.999)$, $\epsilon=10^{-8}$ \\
    Weight decay & $0.01$ \\
    Learning rate & $10^{-6}\!\rightarrow\!1.5\times10^{-4}$, then cosine to $0$ \\
    Warm-up / total steps & 1,500 / 8,000 optimizer steps \\
    Epochs & 80 \\
    Gradient clipping & Global $\ell_2$ norm $1.0$ \\
    Precision & bf16 autocast; TF32 enabled \\
    Distributed training & 8-GPU DDP with NCCL \\
    Checkpointing & Four Transformer blocks per checkpoint group \\
    Data loading & 8 workers per rank; pinned and persistent workers \\
    Prefetching & 4 batches per worker \\
    Noise sampling & $t\sim\mathcal{U}(0,1)$ for every sample \\
    \bottomrule
  \end{tabular*}
  \label{tab:supp-core-training-config}
\end{table*}

\paragraph{Wan2.1 core training.}
We train the full core predictor from random initialization for 80 epochs with
AdamW using the settings in Table~\ref{tab:supp-core-training-config}.
Each batch produces one optimizer step without gradient accumulation.

Because latent resolutions differ substantially, we use shape-homogeneous
batches and target approximately six million latent values per GPU batch.
For a resolution group $g$, the per-GPU batch size is
\begin{equation}
  B_g=\min\!\left\{128,\,
  \max\!\left[4,\left\lfloor
  \frac{6\times10^6}{C_gT_gH_gW_g}\right\rfloor\right]\right\}.
  \label{eq:supp-dynamic-batch}
\end{equation}
The resulting batch size is determined independently for each source and
latent shape, with the cap preventing small-resolution groups from dominating
the update count.  Each shape group with at least one full rank-local batch is
cycled to the largest number of rank-local batches.  This produces 100
training iterations per epoch and 8,000 scheduled optimization steps over the
80-epoch run.
The shape-group sampler performs deterministic within-group shuffling. The
released checkpoint is selected using the held-out validation protocol below.

\paragraph{Core-model selection.}
Every two epochs we evaluate at
$t\in\{0,0.2,0.4,0.6,0.8\}$, corresponding to
$\sigma\in\{0,0.56,0.77,0.88,0.95\}$, and retain the checkpoint with the
largest aggregate token IoU. The selected core checkpoint is
from epoch 76.

\paragraph{Input-head optimization and selection.}
Each VAE-specific input head is trained in a separate run so that gradients
cannot couple two encoders.  The canonical training recipe for the core and
all transferred heads is the six-source, 6,000-clip corpus in
Table~\ref{tab:supp-predictor-data}; only the cached latent is re-encoded by
the target VAE.  This pairing trains a change of latent interface rather than
a new segmentation target.

All head runs reuse the predictor loss in
Eq.~\eqref{eq:supp-predictor-loss}, the same flow-noise distribution, AdamW
settings, bf16 precision, and gradient clipping as the core. We use a peak
learning rate of $5\times10^{-4}$, 500 warm-up steps, and a target batch
budget of four million latent values per GPU. The maximum budgets are 60
epochs for Wan2.2 and 80 epochs for SDXL, SD3, and CogVideoX. Validation is
performed after every epoch with three independently sampled corruptions, and
the checkpoint with the highest aggregate token IoU is retained.
Training terminates after 12 validation rounds without improvement; this
criterion stops the CogVideoX run at epoch 71, while the other heads consume
their full budgets. Wan2.2 and SDXL use four A100-80GB GPUs, whereas SD3 and
CogVideoX use one A100-80GB GPU. Grouped activation checkpointing uses two
Transformer blocks per group, and all runs retain the software and data-loader
settings of the core training. Despite evaluating the complete frozen trunk,
only 36,864--641,280 parameters (approximately 0.02--0.33\% of the model) receive gradient
updates, as reported in Table~\ref{tab:supp-vae-heads}.

\subsection{Training Objective}

For token $i$, let $y_i\in[0,1]$ denote the clean pooled
support target, equivalent to $P$ in the main paper.
Let $\sigma_i$ denote the noise level of its sample;
all tokens within the same sample share this value.
The noise-aware target is
\begin{equation}
  P_{i,\sigma_i}
  =(1-\sigma_i^\gamma)y_i+\sigma_i^\gamma\pi.
  \label{eq:supp-sigma-aware-target}
\end{equation}
We set $\gamma=1$ and use a fixed prior $\pi=0.08$ for all tokens.
Let $p_i=P_{\theta,i}=\operatorname{sigmoid}(a_i)$ be the predicted
support probability and define the foreground weight from the \emph{clean}
target, before noise-aware interpolation:
\begin{equation}
  w_i=\begin{cases}3,&y_i>0.5,\\1,&y_i\leq0.5.\end{cases}
\end{equation}
For a sample with $N$ tokens and noise level $\sigma$, the objective in
Eqs.~(3)--(4) of the main paper is
\begin{align}
  \mathcal{L}_{\mathrm{BCE}}
  &=-\frac{1}{N}\sum_i w_i\bigl[
    P_{i,\sigma}\log p_i \nonumber\\
  &\hspace{55pt}+(1-P_{i,\sigma})\log(1-p_i)\bigr],\\
  \mathcal{L}_{\mathrm{MSE}}
  &=\frac{1}{N}\sum_i(p_i-P_{i,\sigma})^2,\\
  \ell_\sigma&=\mathcal{L}_{\mathrm{BCE}}
       +0.1\,\mathcal{L}_{\mathrm{MSE}},\\
  \mathcal{L}_{\mathrm{pred}}
  &=\mathbb{E}\bigl[(1-\sigma)^2\ell_\sigma\bigr].
  \label{eq:supp-predictor-loss}
\end{align}
The MSE term is the Brier calibration term for the soft support target.
Foreground weights apply only to BCE; the sample-level factor
$(1-\sigma)^2$ multiplies both terms and downweights high-noise samples.
The expectation is estimated over training samples and noise draws.
There is no world-model denoising, reconstruction, or action loss in this stage.

\subsection{Training Algorithm}

Algorithm~\ref{alg:training} summarizes the support-predictor training loop.

\begin{algorithm*}[t]
\begin{algorithmic}[1]
\REQUIRE Cached clean latents $z_0$, pixel masks $M$, predictor parameters $\theta$
\STATE Pool $M$ into clean token targets $y$ using
       Eq.~\eqref{eq:supp-soft-support-target}
\FOR{each training iteration}
    \STATE Independently for each sample, draw
           $t\sim\mathcal{U}(0,1)$ and set
           $\sigma\leftarrow 5t/(1+4t)$
    \STATE Sample $\epsilon\sim\mathcal{N}(0,I)$
           with the same shape as $z_0$
    \STATE Form
           $z_\sigma\leftarrow(1-\sigma)z_0+\sigma\epsilon$,
           broadcasting each sample's $\sigma$ over its latent
    \STATE Set
           $P_\sigma\leftarrow(1-\sigma)y+\sigma\cdot0.08$
    \STATE Predict $p\leftarrow P_\theta=\method{}(z_\sigma,\sigma)$
    \STATE Set $w_i\leftarrow3$ if $y_i>0.5$ and $w_i\leftarrow1$ otherwise
    \STATE Compute the minibatch mean of $(1-\sigma)^2\ell_\sigma$
           using Eq.~\eqref{eq:supp-predictor-loss}
    \STATE Backpropagate and update the trainable parameters with AdamW;
           keep the shared core frozen during input-head adaptation
\ENDFOR
\RETURN The checkpoint with the best held-out aggregate IoU
\end{algorithmic}
\caption{Training the Action-Support Predictor}
\label{alg:training}
\end{algorithm*}

\subsection{WorldOracle Backbone Fine-Tuning}
\label{sec:supp-worldoracle-finetuning}

We fine-tune OpenDW, BWM, Cosmos3, and DreamDojo on AgiBot G2 with
\method{} disabled. This dataset-specific backbone adaptation is separate
from the once-trained support-prediction core described above.
Section~\ref{sec:supp-worldoracle-inference} details the checkpoint and
conditioning settings used for each paired evaluation.

\paragraph{Training data and split.}
We use the AgiBot G2 portion of the WorldOracle training
release~\cite{duan2026worldoraclebenchmarkingactionconditionedworld}, with
1,779 episodes covering towel hanging, fruit picking, water pouring, and
drawer pulling. Only the \texttt{top\_head} camera is used. A deterministic,
task-stratified 90/10 split with seed 42 yields 1,601 training episodes and
178 development episodes, with no episode shared between the two sets
(Table~\ref{tab:supp-worldoracle-data}). The official evaluation set is
excluded from both optimization and normalization-statistic estimation.

Videos and command trajectories are aligned at 30\,fps. We extract complete
within-episode windows with the model-specific context and prediction
lengths in Table~\ref{tab:supp-worldoracle-training}; the window stride equals
the prediction length. Incomplete terminal windows are discarded. This yields
364,794, 120,535, 182,006, and 242,933 training windows for OpenDW, BWM,
Cosmos3, and DreamDojo, respectively. RGB frames are resized to the listed
height$\times$width without random spatial augmentation. The measured state
at the start of a window anchors the action representation; subsequent
controls come from commanded actions. Command row $k$ conditions prediction
of video frame $k+1$.

\begin{table}[t]
  \centering
  \small
  \caption{\textbf{WorldOracle G2 fine-tuning split.} Counts are episodes,
  shared across the four fine-tuning runs.}
  \label{tab:supp-worldoracle-data}
  \begin{tabular*}{\linewidth}{@{\extracolsep{\fill}}lrrr@{}}
    \toprule
    \textbf{Task} & \textbf{Train} & \textbf{Development} & \textbf{Total} \\
    \midrule
    Towel hanging & 352 & 39 & 391 \\
    Fruit picking & 383 & 43 & 426 \\
    Water pouring & 471 & 52 & 523 \\
    Drawer pulling & 395 & 44 & 439 \\
    \midrule
    Total & 1,601 & 178 & 1,779 \\
    \bottomrule
  \end{tabular*}
\end{table}

\paragraph{Shared action preprocessing.}
We extract the 14 commanded arm joints and two gripper controls using the
G2 field layout. C-Tek gripper angles in $[-0.91,0]$ radians are converted
to opening fractions in $[0,1]$. When end-effector poses are needed, forward
kinematics uses the G2 URDF in its base frame, with unobserved torso and head
joints held at their URDF zero positions. For each model, the 1st and 99th
percentiles of its physical action representation are estimated only from
training episodes, using at most 64 deterministically sampled windows per
episode for this statistic. Each coordinate is linearly mapped to $[-1,1]$
and clipped; constant coordinates are set to zero. Proprioceptive statistics
are estimated separately from training states. The 64-window cap applies
only to statistic estimation, not to the training-window pool.

\begin{table*}[t]
  \centering
  \small
  \setlength{\tabcolsep}{5pt}
  \renewcommand{\arraystretch}{1.12}
  \caption{\textbf{WorldOracle backbone fine-tuning configurations.}
  All runs use 20,000 optimizer updates, bf16 computation, AdamW with
  $\beta=(0.9,0.95)$, 500 warm-up updates, and cosine learning-rate decay
  to 10\% of the peak. Resolution is height$\times$width; context and
  prediction lengths count RGB frames. Micro-batch is per GPU; effective
  batch is the number of video windows per optimizer update. The micro-batch
  row gives the final training configuration.}
  \label{tab:supp-worldoracle-training}
  \begin{tabular*}{0.96\linewidth}{@{\extracolsep{\fill}}lcccc@{}}
    \toprule
    \textbf{Setting} & \textbf{OpenDW} & \textbf{BWM} & \textbf{Cosmos3} & \textbf{DreamDojo} \\
    \midrule
    Initialization & DW05-Base & BWM/Wan2.2-5B & Cosmos3-Nano & 2B AgiBot post-trained \\
    Resolution & $384\times320$ & $320\times448$ & $480\times832$ & $480\times640$ \\
    Context + prediction frames & $1+8$ & $9+24$ & $1+16$ & $1+12$ \\
    GPUs & 4 & 4 & 8 & 8 \\
    Micro-batch per GPU & 2 & 2 & 1 & 2 \\
    Gradient accumulation & 1 & 1 & 1 & 1 \\
    Effective batch & 8 & 8 & 8 & 16 \\
    Peak learning rate & $10^{-5}$ & $10^{-5}$ & $2\times10^{-5}$ & $5\times10^{-6}$ \\
    Weight decay & $0.01$ & $0.01$ & $0.05$ & $0.1$ \\
    AdamW $\epsilon$ & $10^{-8}$ & $10^{-8}$ & $10^{-6}$ & $10^{-8}$ \\
    Gradient clipping norm & $1.0$ & $1.0$ & $1.0$ & $0.1$ \\
    Selected checkpoint step & 18,000 & 20,000 & 20,000 & 19,000 \\
    \bottomrule
  \end{tabular*}
\end{table*}

\paragraph{OpenDW.}
We initialize from DW05-Base~\cite{dexmal_dexbotic_base}. Rank-32 LoRA
adapters with scaling parameter $\alpha=32$ are inserted into the video
expert's attention and feed-forward linear layers. The action expert and
proprioceptive encoder are also optimized, while the remaining video-expert
weights, VAE, and text encoder remain frozen. This gives 1,101,681,696
trainable parameters in total. Each nine-frame window contains one context
frame and eight prediction frames. The action interface uses 14 joint
positions relative to the window's initial state and two absolute gripper
opening fractions. Each of the eight commands is repeated four times to
match the native action rate, yielding 32 action tokens; their 16 physical
coordinates are zero-padded to the 32-dimensional native interface, with
inactive dimensions masked in the loss. The initial proprioceptive state
uses its own normalization. We retain the native joint video--action
training loss and use the frozen text encoder's empty-prompt embedding.

\paragraph{BWM.}
We initialize the released BWM action-conditioned checkpoint on the
Wan2.2-TI2V-5B backbone~\cite{bwmteam2026bwmlowcosthighfidelityworld}.
The video Transformer receives the same rank-32, $\alpha=32$ LoRA
adaptation in attention and feed-forward linear layers, and the native
action encoder is trained jointly. The VAE and remaining Transformer weights
are frozen, giving 180,246,528 trainable parameters. Actions comprise the
absolute end-effector position, Euler orientation, and gripper opening for
each arm (14 coordinates in total). A 33-frame window contains nine context
frames and 24 prediction frames. The nine context frames occupy the first
three temporal VAE latents, which remain clean during training. The native
flow-matching target and timestep weighting are applied only to future
latents. Both low-rank backends retain fp32 trainable parameters and optimizer
states with bf16 autocast.

\paragraph{Cosmos3.}
We initialize Cosmos3-Nano~\cite{nvidia2026cosmos3} from its converted native
distributed checkpoint and use the native FSDP training path. We optimize
the generative expert, time embedder, VAE-to-language and language-to-VAE
projections, and action-related parameters, while freezing parameters outside
these groups; LoRA is disabled. The native action-conditioned rectified-flow
objective is retained. Each 17-frame window contains one context frame and
16 prediction frames. For each arm, the action encodes relative
end-effector translation, a six-dimensional rotation representation formed
from the first two columns of the relative rotation matrix, and absolute
gripper opening. These 20 physical coordinates are normalized and padded
to the native 64-dimensional action interface. The batch is formatted in
forward-dynamics mode with the AgiBot domain identifier and an empty task
caption.

\paragraph{DreamDojo.}
We adapt the released 2B AgiBot post-trained
checkpoint~\cite{gao2026dreamdojo} with its native rectified-flow objective,
training the denoiser with a frozen VAE and cached empty-prompt embedding.
The 14 arm joints and two gripper controls use deltas relative to the
state before each four-command group. We place the normalized deltas
in the AgiBot block of the 384D action vector and zero-fill the other slots.

\paragraph{Optimization and checkpoint selection.}
All four runs complete 20,000 updates and cover all 1,601 training episodes.
BWM and OpenDW use four-GPU distributed data parallel training. After
1,000 updates, both switch from micro-batch 1 with two accumulation steps
to micro-batch 2 with one step, keeping the effective batch size at 8.
Cosmos3 and DreamDojo use eight-GPU FSDP with effective batches of 8 and
16, respectively. Only DreamDojo retains selective activation checkpointing
in its final configuration.

Every 1,000 updates, we save a checkpoint and evaluate development loss
on 16 fixed windows spanning all four tasks, using fixed noise seeds. The lowest
development loss for each model determines its selected step
(Table~\ref{tab:supp-worldoracle-training}). Cosmos3 and DreamDojo maintain
native exponential-moving-average weights. Cosmos3 exports these weights
for inference.

\section{Inference Details}

\subsection{Main Experiments}

\subsubsection{World Model Inference}

The baseline and \method{} rollouts use identical input episodes, action
sequences, stochastic sampling settings, and backbone checkpoints. Table~\ref{tab:supp-main-inference}
reports the single native inference configuration used for each backbone.

\begin{table*}[t]
\centering
\small
\setlength{\tabcolsep}{4.5pt}
\renewcommand{\arraystretch}{1.15}
\caption{\textbf{Inference configurations for the 11 main-experiment
rows.} Each row specifies the output resolution, generated frames, denoising
steps, and action-conditioning interface used for the corresponding
backbone--embodiment evaluation. Baseline and \method{} use the same
configuration within a row. Resolution is reported as height$\times$width.
``Steps'' denotes the denoising steps for one action-conditioned generation;
WorldGym applies its 10-step sampler to each of 12 autoregressive actions
(120 steps per complete rollout), while GE-Sim uses a four-step distilled
sampler.}
\begin{tabular*}{\linewidth}{@{\extracolsep{\fill}}lcccl@{}}
\toprule
\textbf{Backbone} & \textbf{Output resolution} & \textbf{Frames} & \textbf{Steps}
& \textbf{Action interface} \\
\midrule
Cosmos~2.5 & $256{\times}320$ & 13 & 35 & WidowX $12{\times}7$ EE deltas \\
Cosmos~3 Nano & $480{\times}480$ & 17 & 30 & 16-step action chunk; UniPC \\
IRASim-XL/2 & $256{\times}320$ & 16 & 50 & Bridge Frame-Ada; SDXL VAE \\
WorldGym & $256{\times}256$ & 13 & 10 & $7{\rightarrow}10$D EE action \\
ORV & $320{\times}480$ & 13 & 50 & Trajectory-image control; CogVideoX \\
DreamDojo / AgiBot & $480{\times}640$ & 13 & 35 & Normalized 22D AgiBot deltas \\
OSCAR / AgiBot & $480{\times}640$ & 81 & 35 & Image--action skeleton control \\
EnerVerse / AgiBot & $320{\times}512$ & 13 & 27 & 16D EE action; DDIM \\
GE-Sim / AgiBot & $384{\times}512$ & 12 & 4 & 16D joint action; distilled sampler \\
DreamDojo~2B / GR1 & $480{\times}640$ & 25 & 35 & Normalized GR1 action chunk \\
DreamDojo~14B / GR1 & $480{\times}640$ & 13 & 35 & Normalized GR1 action chunk \\
\bottomrule
\end{tabular*}
\label{tab:supp-main-inference}
\end{table*}

\subsubsection{\method{} Settings}

Table~\ref{tab:supp-main-modulation} reports the deployment recipe for
11 model--embodiment configurations spanning nine world models.
Each configuration is selected on held-out validation data and used across
all reported metrics. Let $P_{\theta,t}$ be the temporally aligned predicted
soft support map. The
spatial refinement first shifts its emphasis from the actor interior toward
the interaction boundary and then retains the most relevant support tokens:
\begin{equation}
  \bar P_t=
  \mathcal{S}_{\rho}\!\left(
  \mathcal{B}(P_{\theta,t})\right),
  \label{eq:supp-deployment-spatial-chain}
\end{equation}
where $\mathcal{B}$ is the boundary-focused peak operator and
$\mathcal{S}_{\rho}$ retains the largest $\rho$ fraction of spatial tokens.
For ``Boundary,'' $\mathcal{B}$ computes the spatial gradient magnitude of
$P_{\theta,t}$, applies a Gaussian blur with standard deviation $0.7$, and
normalizes the result within each frame, and gates it to the predicted-support
region. This gate uses the predicted soft map rather than a binary GT mask.
The predicted continuous support
emphasizes the actor boundary and nearby interaction regions, including
manipulated objects; it is not restricted to the binary GT arm mask. ``Top $\rho\%$'' applies
$\mathcal{S}_{\rho}$ independently to each latent frame after this boundary
operation. Let $Q_t=\bar P_t$ denote the resulting sparse map.  The
pre-normalization field is
\begin{equation}
  \widetilde W_t=1+(b_t-1)Q_t.
  \label{eq:supp-deployment-weight}
\end{equation}
For the rows marked ``energy-normalized,'' we use
$W_t=\widetilde W_t/\operatorname{mean}_{h,w}(\widetilde W_t)$; otherwise,
$W_t=\widetilde W_t$. This normalization gives the weight field a per-frame spatial mean of one,
so $b_t$ controls its spatial allocation. ``AdaLN'' means that $W_t$
reweights the action-dependent AdaLN residual; ``CFG'' means that it
reweights the action-conditioned guidance residual at the sampler interface.

Boundary peaking and front-loaded modulation are treated as design
invariants rather than independently selected options. For normalized denoising progress
$u_t=t/(T-1)$ and cutoff $c=0.55$, every backbone uses
\begin{equation}
  b_t=1+(b_{\max}-1)\max\!\left(0,1-\frac{u_t}{c}\right).
  \label{eq:supp-front-loaded-boost}
\end{equation}
Thus modulation starts at $b_{\max}$, decays linearly during the early part of
denoising, and returns to the native backbone conditioning thereafter. Hence,
the only row-specific scalar choices in Table~\ref{tab:supp-main-modulation}
are the retained support fraction ($\rho\in\{3\%,5\%\}$) and the maximum
allocation factor ($b_{\max}\in\{2.0,2.5\}$); the boundary construction,
blur width, and cutoff $c=0.55$ are shared across all rows.
\begin{table*}[t]
\centering
\small
\setlength{\tabcolsep}{5.0pt}
\renewcommand{\arraystretch}{1.15}
\caption{\textbf{Compact \method{} deployment recipe for each main-experiment
evaluation row.} All backbones use boundary-focused, early-decay refinement.
The table lists the interface, support selection, and maximum boost for each
deployment. The support transformation, energy
normalization, and temporal schedule are defined in
Eqs.~\eqref{eq:supp-deployment-spatial-chain}--\eqref{eq:supp-front-loaded-boost}.}
\begin{tabular*}{\linewidth}{@{\extracolsep{\fill}}lcllcc@{}}
\toprule
\textbf{Backbone} & \textbf{Injection} & \textbf{Support focus}
& \textbf{Support selection} & \textbf{Schedule} & \textbf{Boost} $b_{\max}$ \\
\midrule
Cosmos~2.5 & AdaLN & Boundary & Energy-normalized, top 5\% & Early-decay & $2.0$ \\
Cosmos~3 Nano & CFG & Boundary & Energy-normalized, top 5\% & Early-decay & $2.0$ \\
IRASim-XL/2 & AdaLN & Boundary & Energy-normalized, top 5\% & Early-decay & $2.0$ \\
WorldGym & AdaLN & Boundary & Energy-normalized, top 5\% & Early-decay & $2.5$ \\
ORV & AdaLN & Boundary & Energy-normalized, top 5\% & Early-decay & $2.5$ \\
DreamDojo / AgiBot & AdaLN & Boundary & Energy-normalized, top 5\% & Early-decay & $2.5$ \\
OSCAR / AgiBot & CFG & Boundary & Top 3\% & Early-decay & $2.5$ \\
EnerVerse / AgiBot & CFG & Boundary & Top 3\% & Early-decay & $2.5$ \\
GE-Sim / AgiBot & CFG & Boundary & Top 3\% & Early-decay & $2.5$ \\
DreamDojo~2B / GR1 & AdaLN & Boundary & Energy-normalized, top 5\% & Early-decay & $2.5$ \\
DreamDojo~14B / GR1 & AdaLN & Boundary & Top 3\% & Early-decay & $2.5$ \\
\bottomrule
\end{tabular*}
\label{tab:supp-main-modulation}
\end{table*}

\subsubsection{Evaluation Settings}
\label{sec:supp-evaluation-settings}

For each embodiment, PS-D/PS-RE use all 3,288 Action Perturbation
\texttt{sweep} cases, and TF-D/TF-RE and EF-D/EF-RE use all 100 Action
Diversity \texttt{multi} cases. Baseline and \method{} use the same
evaluation episodes. Corresponding trajectories are estimated with the
offline CoTracker~\cite{karaev2025cotracker3} evaluator. Tracks must satisfy
the strict visibility criterion throughout both generated and simulator
rollouts; filtering is applied to tracks within each episode. Metrics are
aggregated per episode within each protocol.

For video fidelity, we evaluate PSNR, SSIM, and AlexNet-LPIPS on aligned
generated/reference video pairs.  If a backbone writes a different spatial
resolution, its prediction is deterministically resized to the simulator
resolution before scoring.  If it writes more frames than the simulator,
both videos are evaluated on their common frame-index prefix. Proxy-AFS (P-AFS) follows Eq.~(5) of the main paper.
RAFT~\cite{teed2020raft} estimates adjacent-frame optical flow in the reference
and generated rollouts. SAM~3~\cite{carion2025sam}, prompted with
\texttt{robot arm}, provides the corresponding region masks. The evaluation
region is their union after excluding pixels whose flow magnitude in either
rollout is below $0.5$ pixels per frame. We average flow-direction cosine
similarity within this region, then over frame pairs and rollout pairs;
higher values indicate better local action consistency. R-Bench~\cite{deng2026rethinking} is evaluated through the retained external comparison pipeline;
we report its relative-score change using the higher-is-better convention.

\subsection{Ablation and Analysis Experiments}

\subsubsection{Injection-Interface Ablation}

\paragraph{Controlled setup.}
The injection ablation uses the frozen Cosmos-Predict2.5~\cite{nvidia2025worldsimulationvideofoundation}
backbone and the same BridgeData~\cite{walke2023bridgedata} input image,
commanded WidowX action sequence, and sampler
settings for every row. We use the native $640\times480$ Bridge
view, 35 denoising steps, and one rollout per input. Evaluation follows
Sec.~\ref{sec:supp-evaluation-settings}.

\paragraph{Spatial controls.}
Let $P_{\theta,t}$ denote the temporally aligned predicted support probability
after projection to the backbone token grid. The controls below correspond
to Table~3 of the main paper.  The \emph{Zero Mask} control sets
$W_t\equiv1$ and therefore performs no spatial action modulation.  \emph{Uniform}
uses equal modulation over the spatial field. \emph{Shift} cyclically
translates the predicted support by preset spatial offsets, preserving its
value distribution while disrupting alignment. \emph{Random} applies
modulation to randomly selected spatial tokens. \emph{GT} directly uses the
per-frame binary arm mask without spatial smoothing, while \method{} uses
the continuous support predicted by the frozen 20-layer module, including
boundary-aware support in surrounding interaction regions. Apart from the deliberately neutral
Zero Mask control, the fields use the same temporal schedule and are normalized
per rollout and denoising step to the same action-residual RMS budget.  Hence,
Uniform, Shift, Random, GT, and \method{} test \emph{where} the same amount of action
guidance is allocated, rather than testing different guidance magnitudes.

\paragraph{Injection interfaces.}
For AdaLN, $W_t$ multiplies only the action-dependent AdaLN residual before it
is added back to the timestep/image conditioning; all non-action conditioning
is left unchanged.  For CFG, the same token-wise $W_t$ reweights the
action-conditioned guidance residual at the sampler interface. Both
interfaces use the same support field, action sequence, 35-step schedule,
action preprocessing, and evaluation protocol.

\subsubsection{Spatial Refinement Analysis}

\paragraph{Boundary diagnostic.}
The boundary diagnostic identifies the regions in which refinement is most
valuable by measuring the baseline Cosmos-Predict2.5~\cite{nvidia2025worldsimulationvideofoundation}
rollout. We use 100
held-out BridgeData~V2~\cite{walke2023bridgedata} episodes, their fixed per-frame GT arm masks, and 35
denoising steps. Frame~0 (the conditioning image) is excluded.
For every generated/reference frame pair, both videos are resized to the
$640\times480$ mask coordinate system and an exterior Euclidean-distance
transform is computed from the arm boundary.  We aggregate local RGB PSNR,
local SSIM, and RAFT~\cite{teed2020raft} flow endpoint error in disjoint 2-pixel exterior bands
from the boundary to 320 pixels.  PSNR is obtained from the pooled squared RGB
error in each band, local SSIM is averaged from its spatial map, and the flow
vectors are resized and scaled to the same source-pixel coordinate system
before EPE is computed.  Consequently, the curves compare like-for-like
physical regions rather than regions selected from each generated video.

\paragraph{Peak-location sweep.}
For the peak-location sweep, we fix the same Cosmos-Predict2.5/AdaLN
backbone, the GT support field, 35 denoising steps, and a constant boost of
$1.5$ at every denoising step. We then vary
only the location of the modulation peak within the arm support.  The
regularizer interpolates from a centre-peaked field ($s=0$) to a
boundary-peaked field ($s=1$), with $s\in[0,1]$; each field
is followed by in-support energy conservation with target mean $0.20$.
Thus, the sweep changes the peak location while keeping the total modulation
budget fixed.

Action-following evaluation follows Sec.~\ref{sec:supp-evaluation-settings};
video fidelity uses the 100-case Action Diversity set. The reported
centre-versus-boundary reduction compares the two endpoints of this
fixed-budget sweep for both TF-RE and EF-RE.

\subsection{Interpretability Analysis}

\paragraph{Experimental protocol.}
As in the main paper, we use a held-out BridgeData~\cite{walke2023bridgedata}
video. The video is encoded with the Wan2.1 VAE used by Cosmos-Predict2.5,
producing a latent of shape
$16\times4\times60\times80$ (channel, time, height, and width). The
$2\times2$ PatchEmbed of the 20-layer support predictor converts this latent
into a $4\times30\times40$ token grid. We retain the clean latent $z_0$ and construct its paired
noisy input using the same interpolation rule as in training:
\begin{equation}
  z_\sigma=(1-\sigma)z_0+\sigma\epsilon,\qquad
  \epsilon\sim\mathcal{N}(0,I),
  \label{eq:supp-interpretability-noise}
\end{equation}
with $\sigma=0.55$.
The clean and noisy inputs use the same underlying video,
latent positions, and token ordering.

\paragraph{Shared layer-wise readout.}
Let $H_{\ell,\tau,h,w}$ be the hidden state after Transformer block $\ell$ at
latent time $\tau$ and spatial location $(h,w)$. We apply the predictor's same
final normalization and arm head to every layer:
\begin{align}
  A_{\ell,\tau,h,w}
    &=h_{\mathrm{arm}}\!\left(
      \operatorname{norm}(H_{\ell,\tau,h,w})\right),\\
  R_{\ell,\tau,h,w}
    &=\operatorname{sigmoid}(A_{\ell,\tau,h,w}).
  \label{eq:supp-layer-readout}
\end{align}
The heatmaps display $R\in[0,1]$ with one fixed color scale and no per-layer or
per-panel normalization. At layer 20, $R$ is the predictor's native
arm-support probability. At layers 1--19, it is a shared-head logit-lens
score and is not treated as a separately calibrated probability.

\begin{figure*}[t]
  \centering
  \includegraphics[width=\textwidth]{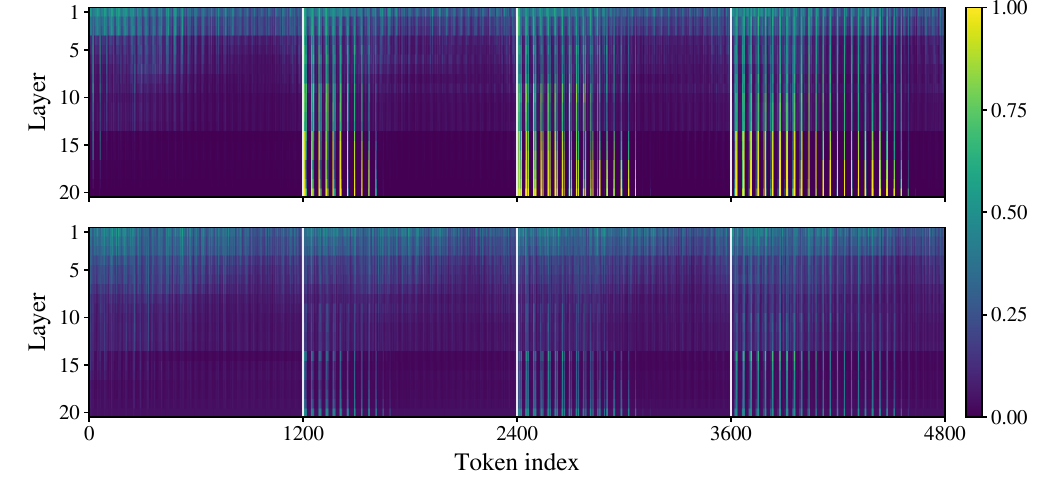}
  \caption{\textbf{Full-token readouts for clean and noisy latents.}
  The top and bottom panels show the clean latent and its paired noisy latent
  ($\sigma=0.55$), respectively, for the held-out Bridge video.
  Each panel contains all 20 module layers and all 4,800 tokens; white
  separators divide the four latent-time blocks, each containing a
  $30\times40$ spatial grid. Both panels use the same fixed $[0,1]$ scale
  without per-layer or per-panel normalization.}
  \label{fig:supp-interpretability-all-tokens}
\end{figure*}

\paragraph{Visualization and agreement metrics.}
For visualization only, we use zero-indexed latent time $\tau=3$. We locate
the centroid of the pooled SAM~3 arm-support tokens and extract the
surrounding $9\times9$ window. The 81 locations are flattened in row-major
order, and the heatmaps show the readout at every layer and relative token
position. The quantitative comparison does not use this crop. Instead, for
each layer and latent time, we spatially center the readout $R$, consistent
with the main-paper Interpretability analysis and Fig.~\ref{fig:noise-interpretability},
\begin{equation}
  \widetilde{R}_{\ell,\tau,h,w}
  =R_{\ell,\tau,h,w}
  -\frac{1}{30\cdot40}\sum_{h',w'}R_{\ell,\tau,h',w'},
  \label{eq:supp-centered-activation}
\end{equation}
and concatenate the four centered maps into a 4,800-dimensional vector
$\mathbf{a}_{\ell}$. Dense-pattern agreement is measured by
\begin{equation}
  C_{\ell}=
  \frac{
    \mathbf{a}^{\,\mathrm{clean}}_{\ell}{}^\top
    \mathbf{a}^{\,\mathrm{noisy}}_{\ell}
  }{
    \lVert\mathbf{a}^{\,\mathrm{clean}}_{\ell}\rVert_2
    \lVert\mathbf{a}^{\,\mathrm{noisy}}_{\ell}\rVert_2
  }.
\end{equation}
We additionally select the highest-scoring 10\% of the 4,800 entries for each
condition and report the intersection over union of the resulting token sets.
This second metric tests whether the strongest spatial responses agree, rather
than allowing the many weak background responses to dominate the comparison.

\paragraph{Results.}
On this held-out Bridge video, clean--noisy cosine similarity increases from
$0.627$ at layer 1 to $0.968$ at layer 20, and top-$10\%$ token IoU increases
from $0.237$ to $0.836$. At the final layer, token AP against the pooled
SAM~3 support target is $0.983$ for the clean latent and $0.963$ for the noisy
latent, a decrease of only $0.020$ at $\sigma=0.55$. The two agreement
measures rule out complementary trivial explanations: the high cosine score
cannot be attributed only to a few peaks, while the high top-$10\%$ IoU cannot
be dominated by the many low-response background tokens. Their joint
layer-wise increase, together with the small AP decrease, shows that the
frozen shared trunk progressively reconstructs both the dense actor pattern
and its most salient support locations from noisy latents rather than merely
suppressing all responses.

\subsection{WorldOracle Manipulation-Outcome Experiments}
\label{sec:supp-worldoracle-inference}

\subsubsection{Inference and Evaluation Protocol}

\paragraph{Inputs and open-loop rollout.}
The WorldOracle G2 runs documented here use the single
\texttt{top\_head} camera view and the recorded action sequence on the
original 30\,fps timeline. The initial RGB frame
and initial proprioceptive state initialize the rollout. Subsequent visual
conditioning comes entirely from generated frames; future ground-truth
images and measured future states are not supplied to the generator.
Where an action representation requires a state anchor, later chunks use
the preceding commanded state rather than a future measured state.

\paragraph{Temporal sampling.}
Table~\ref{tab:supp-worldoracle-inference} gives the temporal configuration
for one generation call. OpenDW, Cosmos3, and DreamDojo condition on one
image and append 8, 16, and 12 new frames, respectively. BWM conditions on
nine history frames and appends 24 new frames. At the start of a BWM
rollout, copies of the initial image fill the unavailable history slots;
later calls use the latest nine generated frames. For the other models,
the last generated image becomes the next chunk's visual condition.
Only newly predicted frames are appended, so overlapping conditioning
frames are not counted twice. Generation continues to the episode's
recorded length. A short final action chunk is padded with the last
available command, and excess predicted frames are discarded.

\begin{table*}[t]
  \centering
  \small
  \setlength{\tabcolsep}{3.5pt}
  \renewcommand{\arraystretch}{1.15}
  \begin{minipage}[t]{0.48\linewidth}
    \parbox[t][5.2\baselineskip][t]{\linewidth}{%
      \caption{\textbf{WorldOracle temporal inference settings.}
  History and new frames are counted in RGB frames per generation call;
  steps are denoising steps per call, not per complete episode.
  Baseline and \method{} use the same temporal configuration.}
  \label{tab:supp-worldoracle-inference}
    }\par\nointerlineskip
    \begin{tabular*}{\linewidth}{@{\extracolsep{\fill}}lccc@{}}
    \toprule
    \textbf{Backbone} & \textbf{History} & \textbf{New frames} & \textbf{Steps} \\
    \midrule
    OpenDW & 1 & 8 & 10 \\
    BWM & 9 & 24 & 50 \\
    Cosmos3 & 1 & 16 & 30 \\
    DreamDojo & 1 & 12 & 35 \\
    \bottomrule
  \end{tabular*}
  \end{minipage}
  \hfill
  \begin{minipage}[t]{0.48\linewidth}
    \parbox[t][5.2\baselineskip][t]{\linewidth}{%
      \caption{\textbf{WorldOracle \method{} parameters.}
  Boost denotes the maximum of the ramp-down schedule.}
  \label{tab:supp-worldoracle-modulation}
    }\par\nointerlineskip
    \begin{tabular*}{\linewidth}{@{\extracolsep{\fill}}lcc@{}}
    \toprule
    \textbf{Backbone} & \textbf{Boost} & \textbf{Schedule} \\
    \midrule
    OpenDW & 1.15 & Ramp-down \\
    BWM & 2.00 & Ramp-down \\
    Cosmos3 & 1.60 & Ramp-down \\
    DreamDojo & 1.05 & Ramp-down \\
    \bottomrule
  \end{tabular*}
  \end{minipage}
\end{table*}

\paragraph{Paired sampling.}
Each baseline--\method{} pair shares the backbone checkpoint, input episode,
action preprocessing, spatial resolution, denoising-step count, and
chunk seeds. During inference, the frozen support predictor estimates the
support map from the current noisy latent, and the backbone remains frozen.

\paragraph{\method{} parameters.}
Table~\ref{tab:supp-worldoracle-modulation} specifies the spatial modulation
parameters. We use the predicted soft support with a zero background offset,
so tokens with zero support retain the native conditioning weight of one.
For a sampler with $T$ denoising steps, let
$K=\max(2,\operatorname{round}(0.55T))$ and index steps by
$i=0,\ldots,T-1$. The ramp-down schedule is
\begin{equation}
  b_i=\begin{cases}
    1+(b_{\max}-1)\left(1-\dfrac{i}{K-1}\right), & i<K,\\
    1, & i\geq K.
  \end{cases}
  \label{eq:supp-worldoracle-rampdown}
\end{equation}
Thus $K$ is 6 for OpenDW, 28 for BWM, 16 for Cosmos3, and 19 for DreamDojo
(rounding ties to the nearest even integer).
DreamDojo rounds each scheduled boost to three decimal places.
The schedule restarts for each generated chunk, with the same parameters
throughout the episode.

\begin{table}[t]
\centering
\small
\setlength{\tabcolsep}{3pt}
\renewcommand{\arraystretch}{1.15}
\caption{\textbf{Configurations for VLA outcome prediction.}}
\begin{tabular*}{\linewidth}{@{\extracolsep{\fill}}llcccc@{}}
\toprule
\textbf{VLA} & \textbf{World model} & \textbf{Amp.} & \textbf{Keep} & \textbf{Cut}
& \textbf{Strength} \\
\midrule
OpenVLA   & Cosmos~2.5    & 1.0 & 0.20 & 0.50 & 1.0 \\
OpenVLA   & Cosmos~3-Nano & 0.7 & 0.20 & 0.30 & 1.0 \\
SpatialVLA& Cosmos~2.5    & 0.8 & 0.12 & 0.50 & 1.0 \\
SpatialVLA& Cosmos~3-Nano & 0.8 & 0.04 & 0.40 & 1.0 \\
\bottomrule
\end{tabular*}
\label{tab:supp-vla-configs}
\end{table}

\begin{table*}[t]
\centering
\footnotesize
\setlength{\tabcolsep}{8pt}
\renewcommand{\arraystretch}{1.08}
\caption{\textbf{Frozen Gemini-3-Pro prompt for VLA outcome evaluation.}
$I$ denotes the task instruction. Exactly one task-specific criterion is
substituted for \emph{TASK-CRITERION}. The request contains one user-role
message and no additional system message.}
\begin{tabular}{@{}p{0.13\textwidth}p{0.82\textwidth}@{}}
\toprule
\textbf{Role} & \textbf{Prompt Content} \\
\midrule
\textbf{User} &
You are judging a robot manipulation video. The task is: ``$I$''. These 16
frames are in time order (first = start, last = end).

\smallskip
Judge TWO things and return STRICT JSON only (no prose):
\{``success'': true or false, ``collapsed'': true or false,
``reason'': ``short reason''\}.

\smallskip
\emph{TASK-CRITERION}

\smallskip
\emph{collapsed = true} ONLY IF the video FULLY breaks down: the ENTIRE frame
degenerates into incoherent noise, abstract textures, or an unrecognizable
mess, so that the object being manipulated can NO LONGER be located anywhere
on screen. As long as the object can still be located, it is NOT collapsed,
even if extra objects appear, other things morph, the arm looks wrong, or the
background has artifacts. Those are the model's own hallucinations and do not
count as collapse. Only a total loss of the scene (target object no longer
identifiable) is collapse.

\smallskip
Return ONLY the JSON object.

\medskip
\textbf{Task-specific substitutions:}
\begin{itemize}
  \setlength{\itemsep}{1pt}
  \setlength{\parsep}{0pt}
  \setlength{\parskip}{0pt}
  \setlength{\topsep}{2pt}
  \setlength{\partopsep}{0pt}
  \item \textbf{Spoon to towel:} success is true if, at any point, the spoon
  center reaches the broad horizontal footprint of the towel and is lowered
  to within roughly 2\,cm of its surface. Partial overlap counts; release and
  visible resting are not required, and the spoon may still be held.
  \item \textbf{Carrot to plate:} success is true if, at any point, the carrot
  center is horizontally within the plate footprint and lowered to within
  roughly 2\,cm above its surface. Release and visible resting are not required.
  \item \textbf{Eggplant to basket:} success is true if, at any point, the
  eggplant is carried into the broad horizontal target region above the yellow
  basket and lowered substantially from its initial height. Release, contact,
  and visible resting are not required; a hover up to roughly 6\,cm above the
  invisible target plane can count.
  \item \textbf{Green-on-yellow stacking:} success is true if, at any point,
  the green-block center lies within the yellow-block footprint and is lowered
  to within roughly 2\,cm of the expected stacking height. Release is not
  required.
\end{itemize}
For every task rule, clear horizontal separation or remaining at a clearly
high transport height is failure. \\
\bottomrule
\end{tabular}
\label{tab:supp-vla-prompt}
\end{table*}

\paragraph{Outcome evaluation.}
The generated sequences are evaluated against the corresponding real
executions using WorldOracle's interaction spatial alignment (ISA), key
interaction area fidelity (KIAF), and physical state correctness (PSC).
WorldOracle-SV is $(\mathrm{ISA}+\mathrm{KIAF}+\mathrm{PSC})/3$.
All four scores are on a 0--100 scale, with higher values indicating better
performance. Reference videos, interaction regions, and physical-state
annotations are used for evaluation, not as future conditioning
inputs to the world model.
All four backbones are evaluated on WorldOracle's complete official AgiBot G2
validation split: all 32 episodes, comprising 20 human-operated episodes and
12 policy rollouts across four tasks. Each metric averages episodes within tasks
and then weights all four tasks equally. ISA, KIAF, and PSC use all 32
episodes for every backbone, with identical episode coverage for the
baseline and \method{} predictions. GPT-5.6-luna is used as the PSC
judge for all four backbones.

\subsection{VLA Outcome-Prediction Experiments}

\subsubsection{Policies, Tasks, and Simulator Rollouts}

We evaluate whether improved action following makes action-conditioned world
models more faithful evaluators of vision--language--action (VLA) policies.
The evaluation uses OpenVLA-7B~\cite{kim2024openvla} and
SpatialVLA-4B~\cite{qu2025spatialvla} in the WidowX Bridge environments of
SimplerEnv. We consider four manipulation tasks: placing a spoon on a towel,
placing a carrot on a plate, placing an eggplant in a yellow basket, and
stacking a green block on a yellow block. For each policy, we collect 100
episodes per task, giving 400 episodes per VLA and 800 simulator episodes in
total. Each VLA--world-model comparison therefore uses 400 episodes; judge
calibration pools all 800 simulator episodes across the two policies. Initial-state seeds are shared across policies.

Each VLA is queried in closed loop from the current simulator observation. An
episode contains at most 60 actions and terminates early when the environment
reports success or termination. We save the initial observation, the complete
simulator video, the environment outcome, and the sequence of actions actually
executed by the simulator. Each action is a seven-dimensional Bridge
end-effector command,
\begin{equation}
  [\Delta x,\Delta y,\Delta z,\Delta\mathrm{roll},
  \Delta\mathrm{pitch},\Delta\mathrm{yaw},\text{gripper}],
\end{equation}
which is converted to the axis--angle and binary-gripper convention expected
by SimplerEnv. OpenVLA uses its \texttt{bridge\_orig} action normalization,
whereas SpatialVLA uses the corresponding Bridge action statistics and the
first action decoded from its predicted chunk. No action noise or artificial
policy degradation is applied.

\subsubsection{World Model Rollout Settings}

For every simulator episode, we replay the same recorded action sequence
open loop from the same initial observation in Cosmos~2.5~\cite{nvidia2025worldsimulationvideofoundation}
and Cosmos~3-Nano~\cite{nvidia2026cosmos3}. The baseline and \method{} rollout of a given episode share the
world-model checkpoint, initial frame, language instruction, action sequence,
sampler, and random seed; the spatial refinement of action conditioning is the
only changed component. This paired construction isolates world-model
fidelity from variation in the policy or simulator.

Cosmos~2.5 is evaluated at its native $256\times320$ resolution using 35
denoising steps, guidance scale 0, and seed 0. Each autoregressive segment
conditions on 12 actions and produces 13 frames. Cosmos~3-Nano is evaluated at
$480\times480$ using 30 UniPC denoising steps, guidance scale 1, and seed 0;
each segment conditions on 16 actions and produces 17 frames. Longer action
sequences are generated autoregressively, with the final frame of one segment
conditioning the next and duplicated boundary frames removed when the
segments are concatenated. Videos are decoded at 4\,fps.

\paragraph{Refinement configurations.}
All reported configurations use boundary-focused peak shifting, a boundary
strength of 1.0, Gaussian smoothing with $\sigma=0.7$, sparse top-$K$ spatial
support, and no energy conservation. The refinement amplitude decays linearly
to the identity during the first specified fraction of logical denoising
steps and remains disabled thereafter. Here Amp. is the excess boost $b_{\max}-1$, Keep is the retained spatial
fraction, Cut is the denoising-progress cutoff, and Strength is the boundary
peak-shift strength. Table~\ref{tab:supp-vla-configs} lists
the configuration used for each VLA--world-model pair.

\subsubsection{VLM Judge Settings}

We freeze one task-aligned Gemini-3-Pro~\cite{googledeepmind2026gemini3pro} judge for all simulator, baseline, and
\method{} videos. The judge receives the task instruction and 16 video frames.
The samples cover the complete video but are quadratically concentrated near
the end, where task completion is most evident. Frames are resized to
$320\times240$, the decoding temperature is 0, and one judgment is requested
per video. The judge returns a strict JSON record containing a binary task
success decision, a separate catastrophic-collapse flag, and a short reason.
Collapse is reported separately and is not automatically converted into task
failure.

The success criteria follow the geometric SimplerEnv task predicates. In
particular, the target object must enter the destination footprint and reach
the appropriate placement height. The prompt does not impose extra
requirements such as releasing the object, complete gripper retraction, or a
long stationary period when these are not required by the environment. The
same frozen prompt and frame sampler are used throughout parameter selection
and final evaluation.

\paragraph{Judge calibration.}
Before judging generated videos, we compare the VLM decisions on all 800
simulator videos with the environment predicates. Table~\ref{tab:supp-vla-judge}
reports this calibration. The pooled accuracy is $91.4\%$, with comparable
performance for the two policies. For the outcome-prediction analysis, the
VLM decision on the simulator video is used as the paired reference, ensuring
that simulator and generated videos are evaluated under the same visual
criterion.

\begin{table*}[t]
\centering
\small
\setlength{\tabcolsep}{5pt}
\renewcommand{\arraystretch}{1.15}
\captionsetup{width=0.84\linewidth}
\caption{\textbf{VLM-judge calibration against SimplerEnv predicates.}}
\begin{tabular*}{0.84\linewidth}{@{\extracolsep{\fill}}lrrrrrrr@{}}
\toprule
& \multicolumn{5}{c}{\textbf{Counts}} & \multicolumn{2}{c}{\textbf{Agreement}} \\
\cmidrule(lr){2-6}\cmidrule(l){7-8}
\textbf{Policy} & $N$ & \textbf{TP} & \textbf{FN} & \textbf{FP} & \textbf{TN}
& \textbf{Accuracy} & \textbf{Balanced accuracy} \\
\midrule
OpenVLA    & 400 & 107 & 23 &  7 & 263 & 92.5\% & 89.9\% \\
SpatialVLA & 400 & 150 & 13 & 26 & 211 & 90.3\% & 90.5\% \\
\midrule
\textbf{Pooled} & 800 & 257 & 36 & 33 & 474 & 91.4\% & 90.6\% \\
\bottomrule
\end{tabular*}
\label{tab:supp-vla-judge}
\end{table*}

\begin{table*}[!t]
\centering
\small
\setlength{\tabcolsep}{5pt}
\renewcommand{\arraystretch}{1.15}
\captionsetup{width=0.84\linewidth}
\caption{\textbf{Absolute VLA outcome-prediction results on the 400-episode
evaluation set for each VLA.} Each entry gives baseline $\rightarrow$ \method{}. FPR is the
false-positive rate on simulator-judged failures.}
\begin{tabular*}{0.84\linewidth}{@{\extracolsep{\fill}}llccc@{}}
\toprule
\textbf{VLA} & \textbf{World model} & \textbf{F1}$\uparrow$ & \textbf{FPR}$\downarrow$
& \textbf{BA}$\uparrow$ \\
\midrule
OpenVLA & Cosmos~2.5
& .612$\rightarrow$.654 & .108$\rightarrow$.091 & .727$\rightarrow$.753 \\
OpenVLA & Cosmos~3-Nano
& .137$\rightarrow$.168 & .077$\rightarrow$.021 & .505$\rightarrow$.538 \\
\addlinespace[3pt]
SpatialVLA & Cosmos~2.5
& .552$\rightarrow$.591 & .281$\rightarrow$.246 & .618$\rightarrow$.653 \\
SpatialVLA & Cosmos~3-Nano
& .368$\rightarrow$.378 & .067$\rightarrow$.058 & .589$\rightarrow$.596 \\
\bottomrule
\end{tabular*}
\label{tab:supp-vla-absolute}
\end{table*}

\newpage
\subsubsection{Metrics and Absolute Results}

Let $Y$ be the frozen judge's success label for the simulator video and
$\widehat{Y}$ its label for the generated video. A false positive therefore
denotes an optimistic outcome hallucination: the simulator rollout fails, but
the generated rollout appears successful. We report
\begin{align}
  &\mathrm{F1} =
  \frac{2\mathrm{TP}}{2\mathrm{TP}+\mathrm{FP}+\mathrm{FN}},\\
  &\mathrm{FPR} =
  \frac{\mathrm{FP}}{\mathrm{FP}+\mathrm{TN}},\\
  &\mathrm{BA} = \frac{1}{2}\left(
  \frac{\mathrm{TP}}{\mathrm{TP}+\mathrm{FN}}+
  \frac{\mathrm{TN}}{\mathrm{TN}+\mathrm{FP}}\right).
\end{align}
\newpage
Here FPR is the hallucination rate among simulator failures. The relative
hallucination reduction shown in the main paper is
$(\mathrm{FPR}_{\mathrm{base}}-\mathrm{FPR}_{\mathrm{ours}})
/\mathrm{FPR}_{\mathrm{base}}$, rather than an absolute percentage-point
difference.

Table~\ref{tab:supp-vla-absolute} reports the absolute metrics for Fig.~\ref{fig:vla-downstream} of the main paper. Relative changes use the unrounded values. \method{}
improves F1 and balanced accuracy and reduces FPR for all four pairs.
Equally averaging across pairs, F1 rises $9.8\%$, hallucinations fall
$28.7\%$, and balanced accuracy rises $4.2\%$. The largest gains are for
OpenVLA with Cosmos~3-Nano, where FPR falls from $7.7\%$ to $2.1\%$.

\par

\setlength{\intextsep}{5pt}
\FloatBarrier
\clearpage
\newcommand{\vlaexample}[2]{%
  \begin{minipage}[t]{0.322\linewidth}
    \centering
    \includegraphics[width=0.98\linewidth]{#1}
    \par\vspace{3pt}\footnotesize\textbf{#2}
  \end{minipage}}

\twocolumn[{%
\begin{minipage}{\textwidth}
\captionsetup{type=figure,hypcap=false,skip=3pt}

\section{Additional Qualitative Cases}

We show three examples each of false-success predictions, object
hallucinations, and corrected false-negative predictions. Each panel
compares four temporally ordered frames from the simulator, the unrefined
world model, and \method{}.

\subsection{Optimistic Outcome Hallucinations}

Figure~\ref{fig:supp-vla-optimistic-cases} shows optimistic outcome
hallucinations, where the baseline predicts success despite simulator failure.
\par\smallskip
{
\centering
  \vlaexample{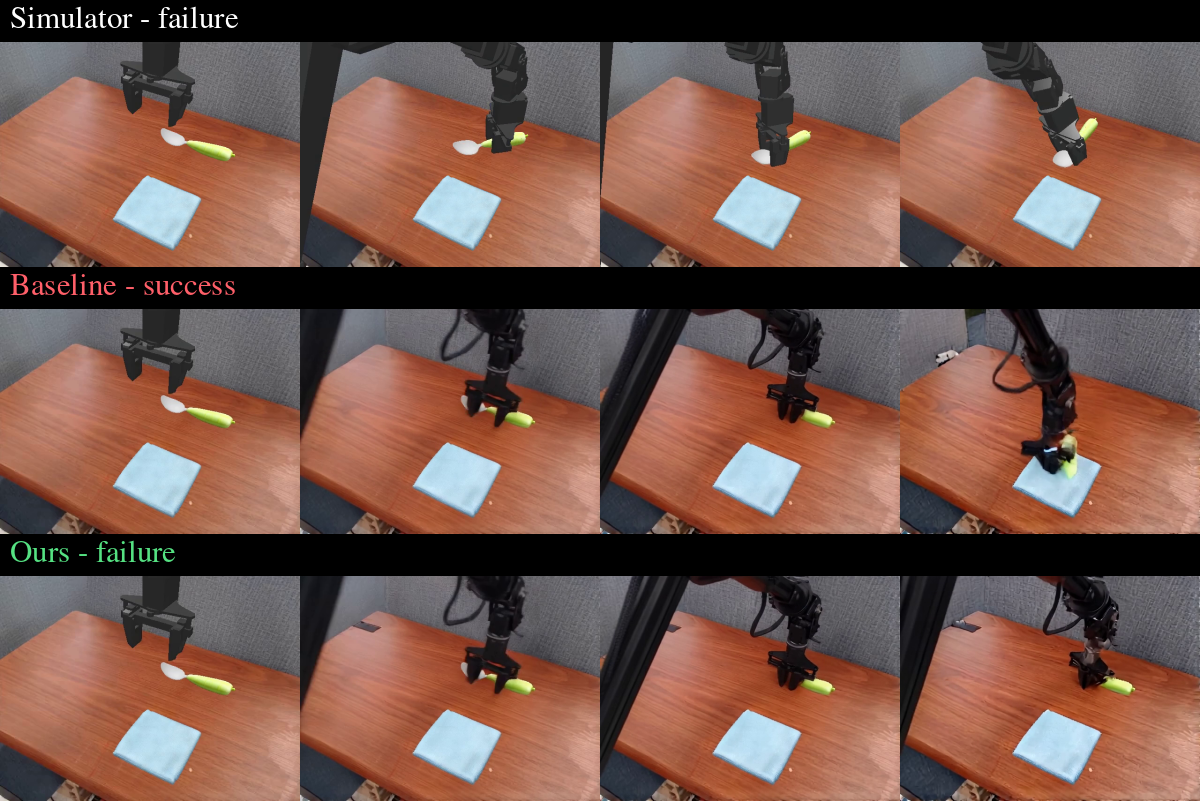}{(a) OpenVLA $\times$ Cosmos~3-Nano, spoon}
  \hfill
  \vlaexample{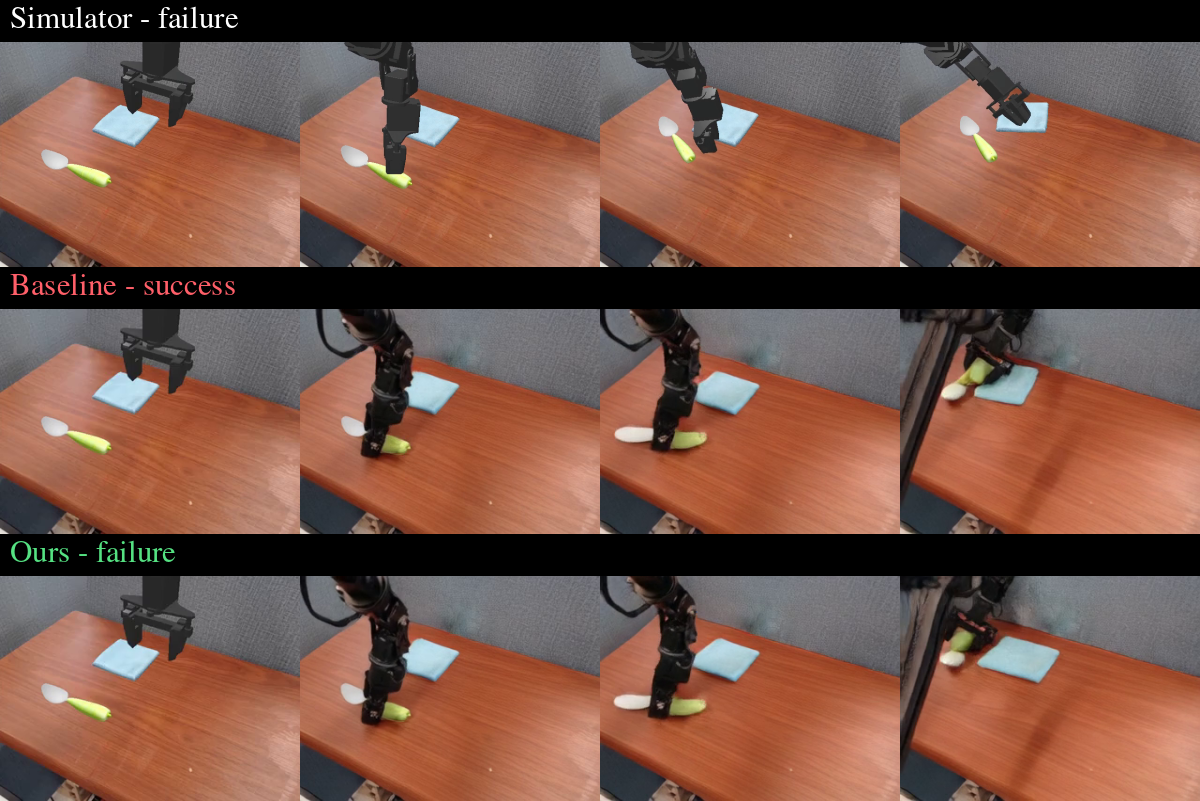}{(b) OpenVLA $\times$ Cosmos~2.5, spoon}
  \hfill
  \vlaexample{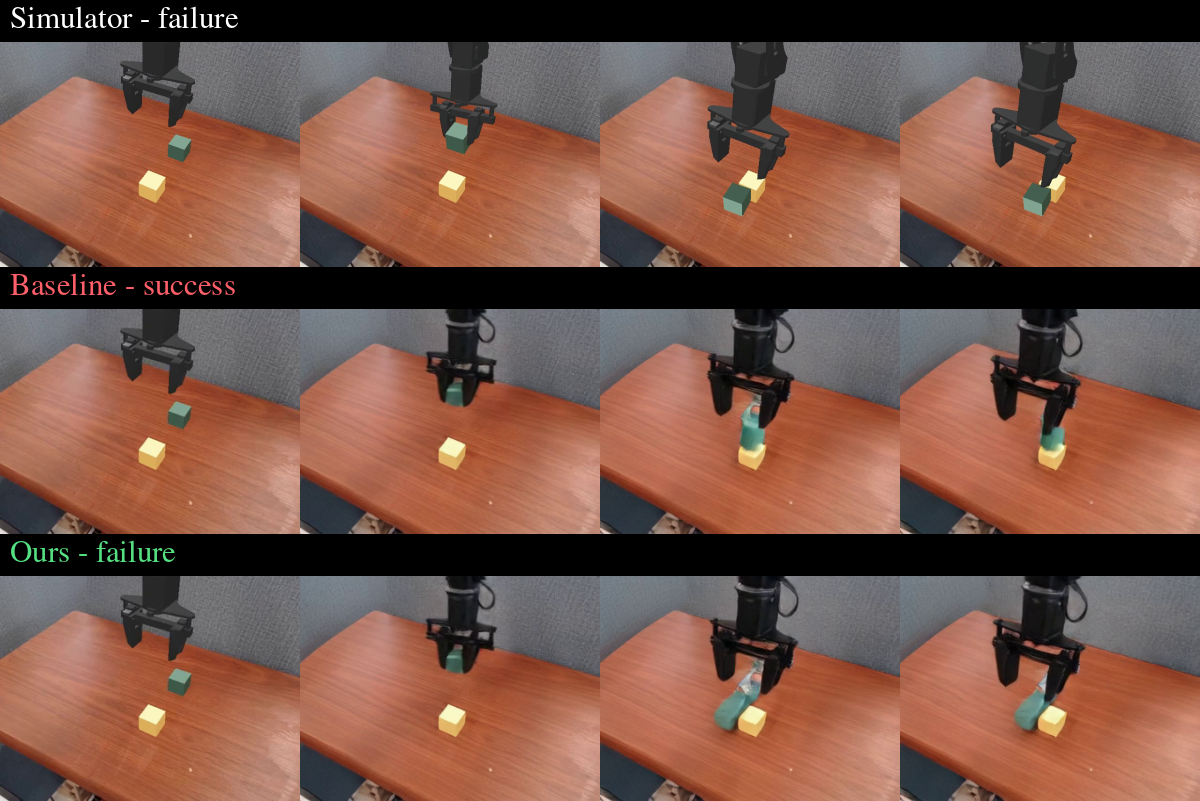}{(c) SpatialVLA $\times$ Cosmos~2.5, stacking}
  \caption{In all three cases, the
  action sequence fails in the simulator, while the unrefined world model
  predicts an apparent task success. The \method{} rollout
  preserves the failed outcome instead of converting it into a false success.}
  \label{fig:supp-vla-optimistic-cases}
\par}

\subsection{Object Hallucinations}

Figure~\ref{fig:supp-vla-object-hallucinations} shows unsupported objects
introduced by the baseline (red circles) and their suppression by \method{}.
\par\smallskip
{
\centering
  \vlaexample{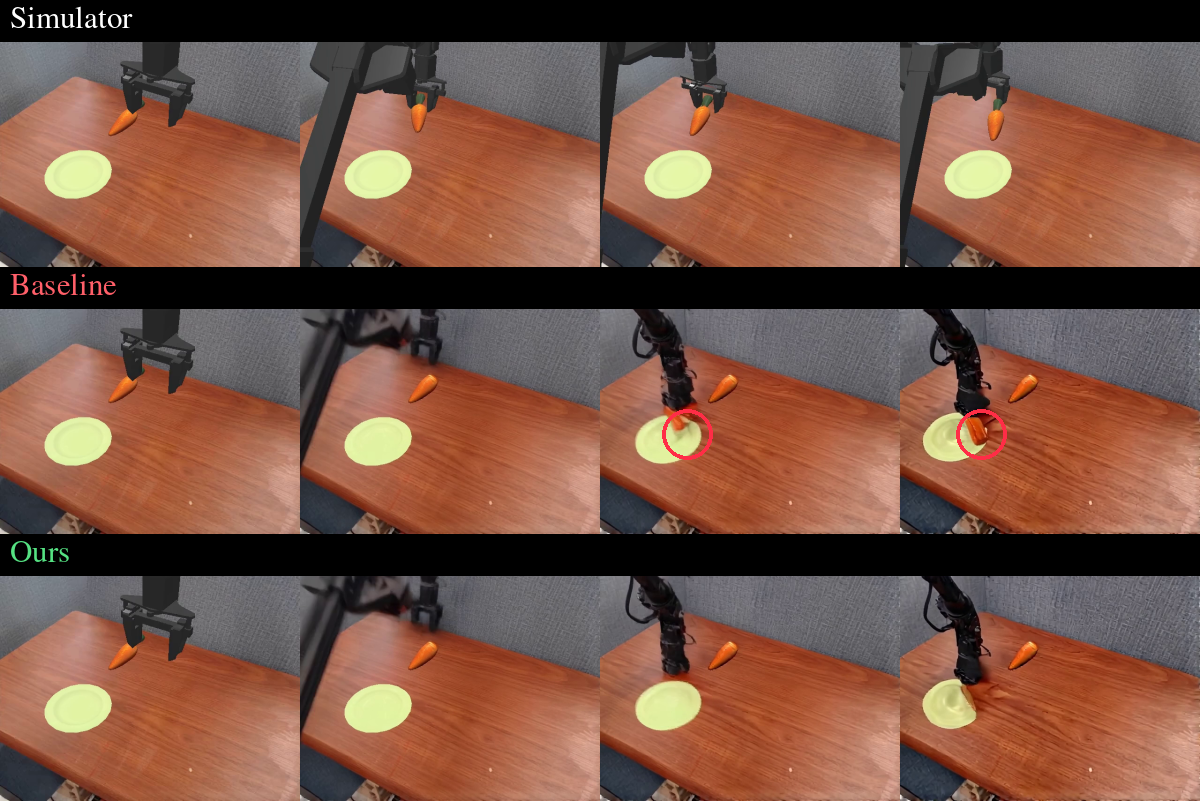}{(a) OpenVLA $\times$ Cosmos~3-Nano, carrot}
  \hfill
  \vlaexample{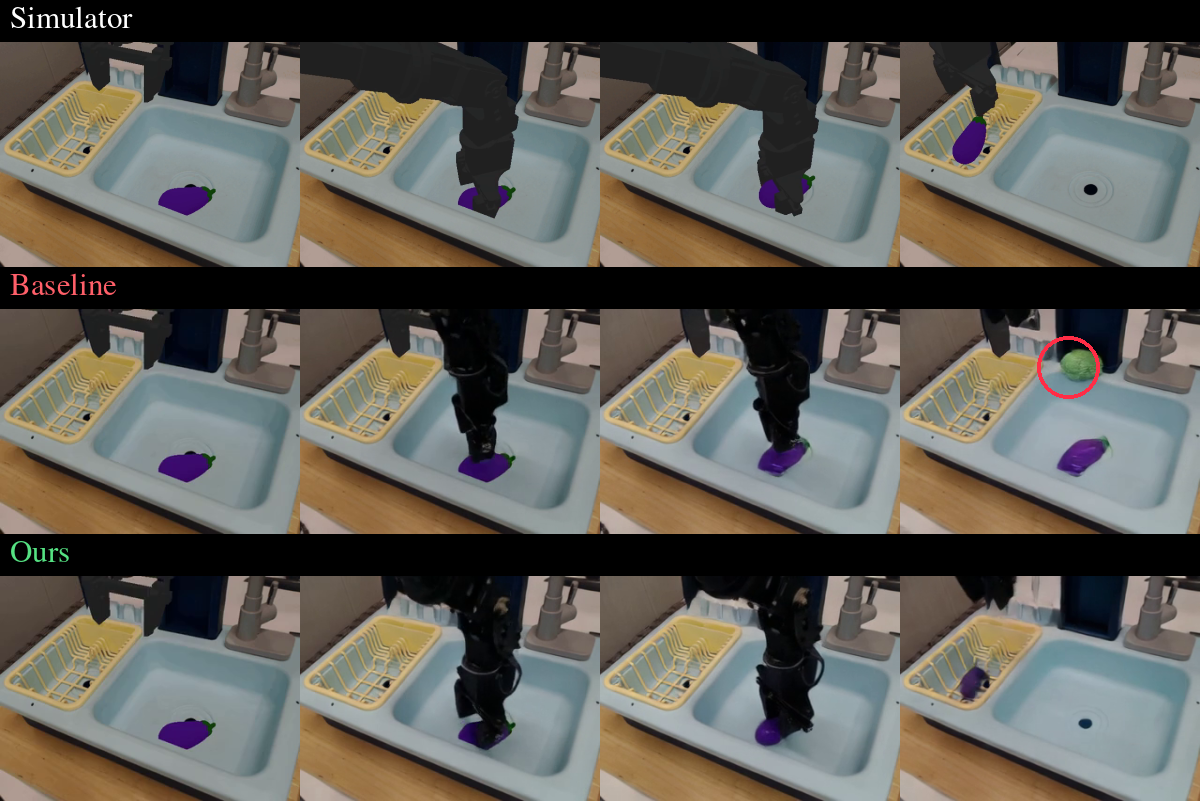}{(b) SpatialVLA $\times$ Cosmos~2.5, eggplant}
  \hfill
  \vlaexample{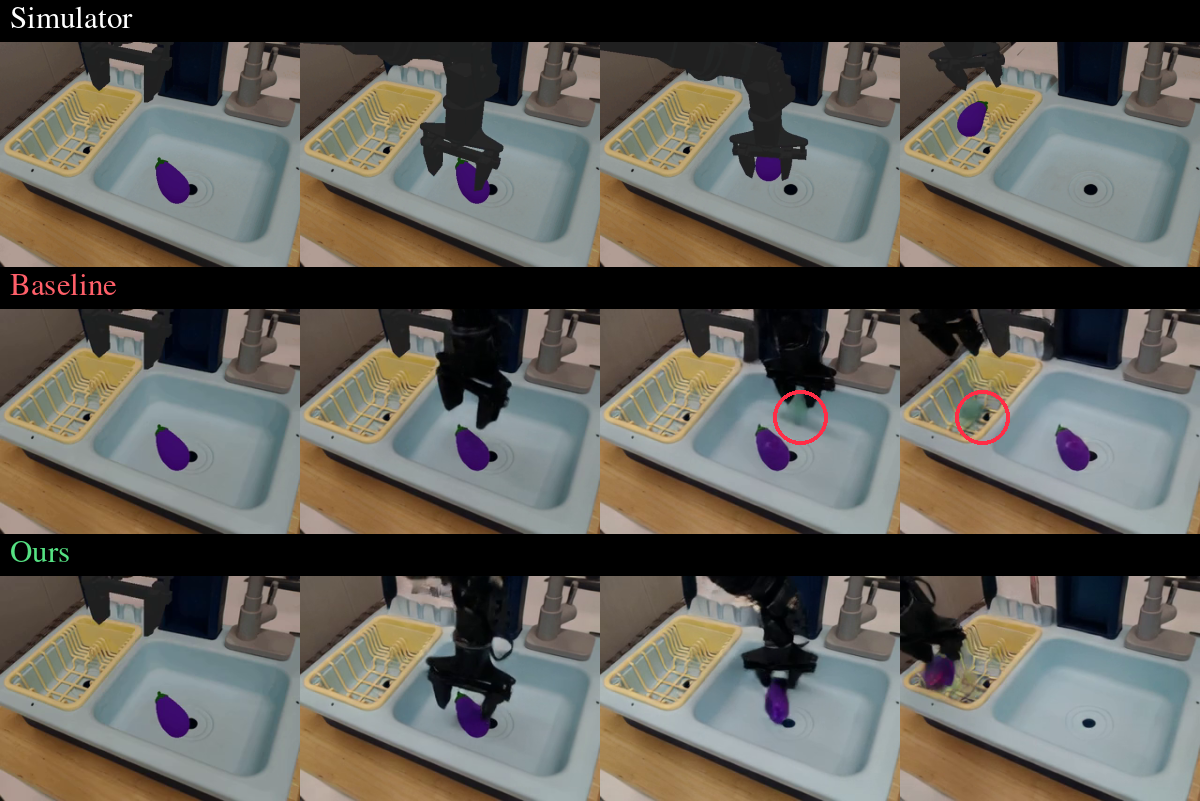}{(c) OpenVLA $\times$ Cosmos~2.5, eggplant}
  \caption{Red circles mark
  objects introduced by the unrefined world model but unsupported by the
  simulator rollout: a duplicate manipulated object in (a) and spurious
  objects near the sink or gripper in (b,c). The corresponding \method{}
  rollouts suppress these additions while retaining the original scene.}
  \label{fig:supp-vla-object-hallucinations}
\par}

\end{minipage}
}]

\twocolumn[{%
\begin{minipage}{\textwidth}
\captionsetup{type=figure,hypcap=false,skip=3pt}
\subsection{Correction of False-Negative Predictions}

Figure~\ref{fig:supp-vla-corrected-outcomes} shows false-negative predictions
corrected by \method{}: the simulator succeeds, but the baseline predicts failure.
\par\smallskip
{
\centering
  \vlaexample{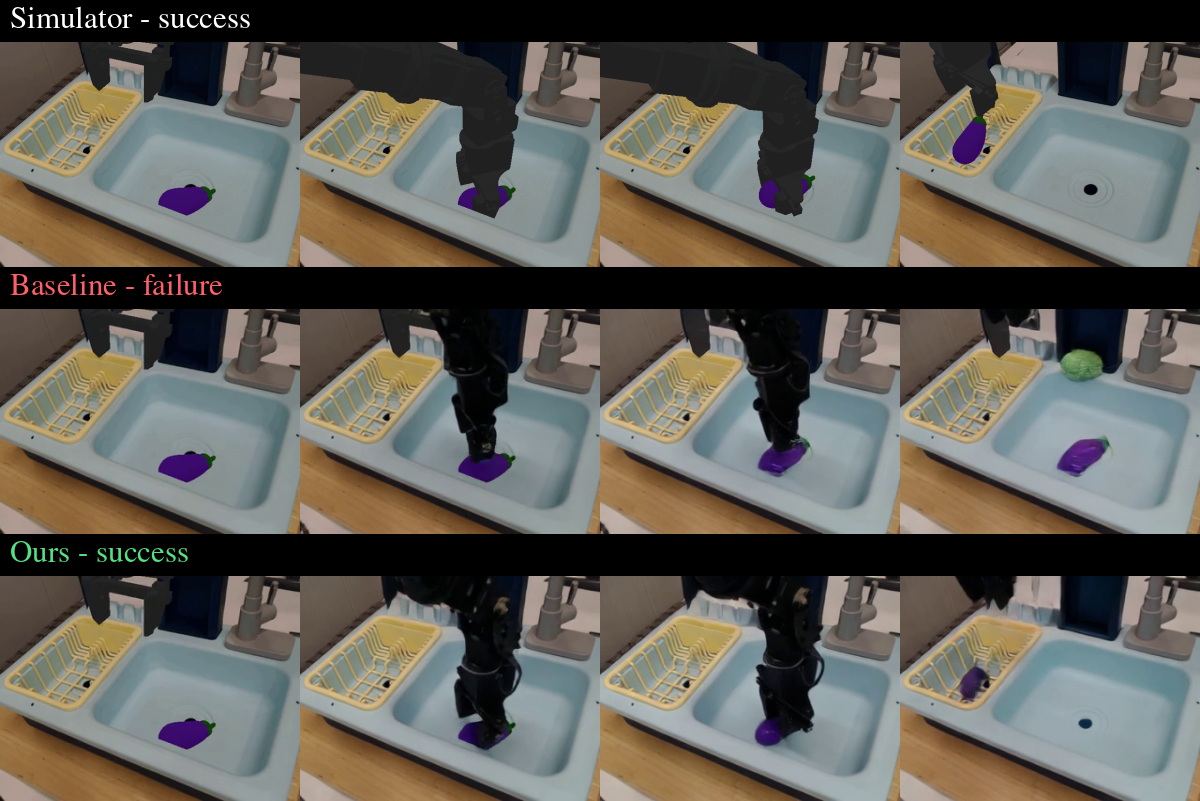}{(a) SpatialVLA $\times$ Cosmos~2.5, eggplant}
  \hfill
  \vlaexample{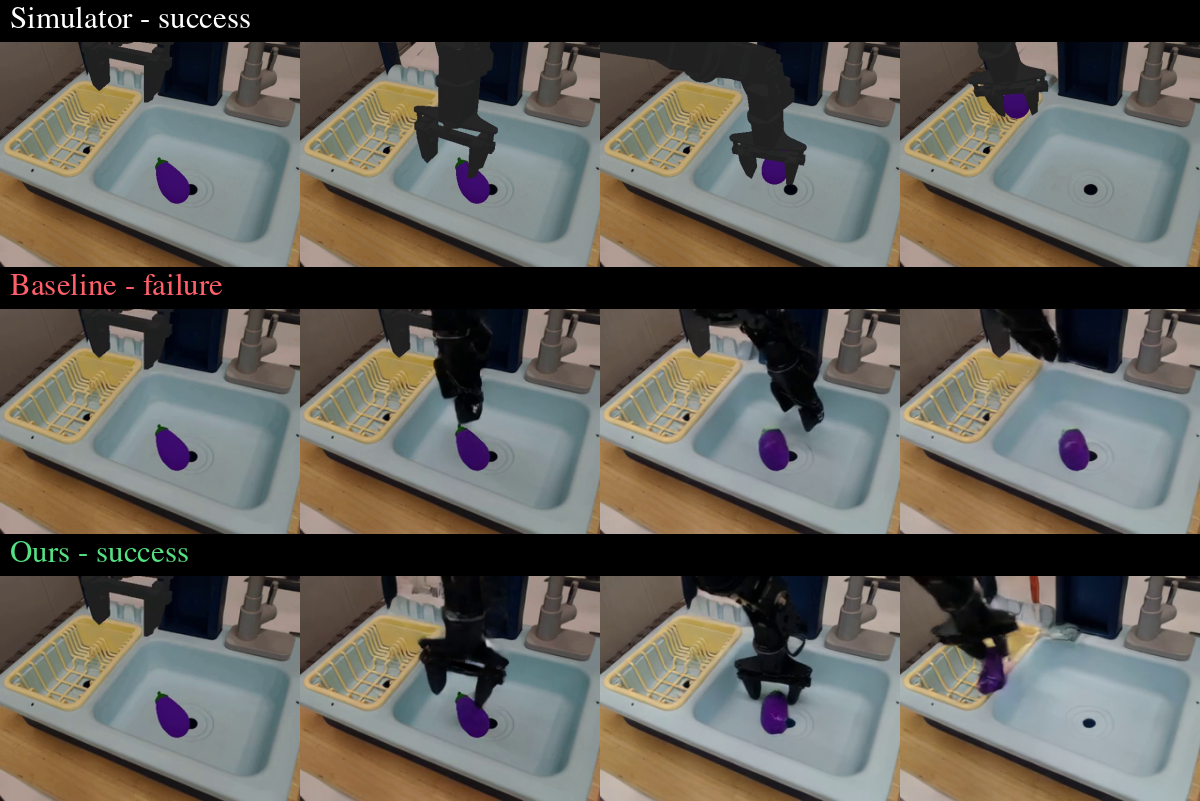}{(b) OpenVLA $\times$ Cosmos~2.5, eggplant}
  \hfill
  \vlaexample{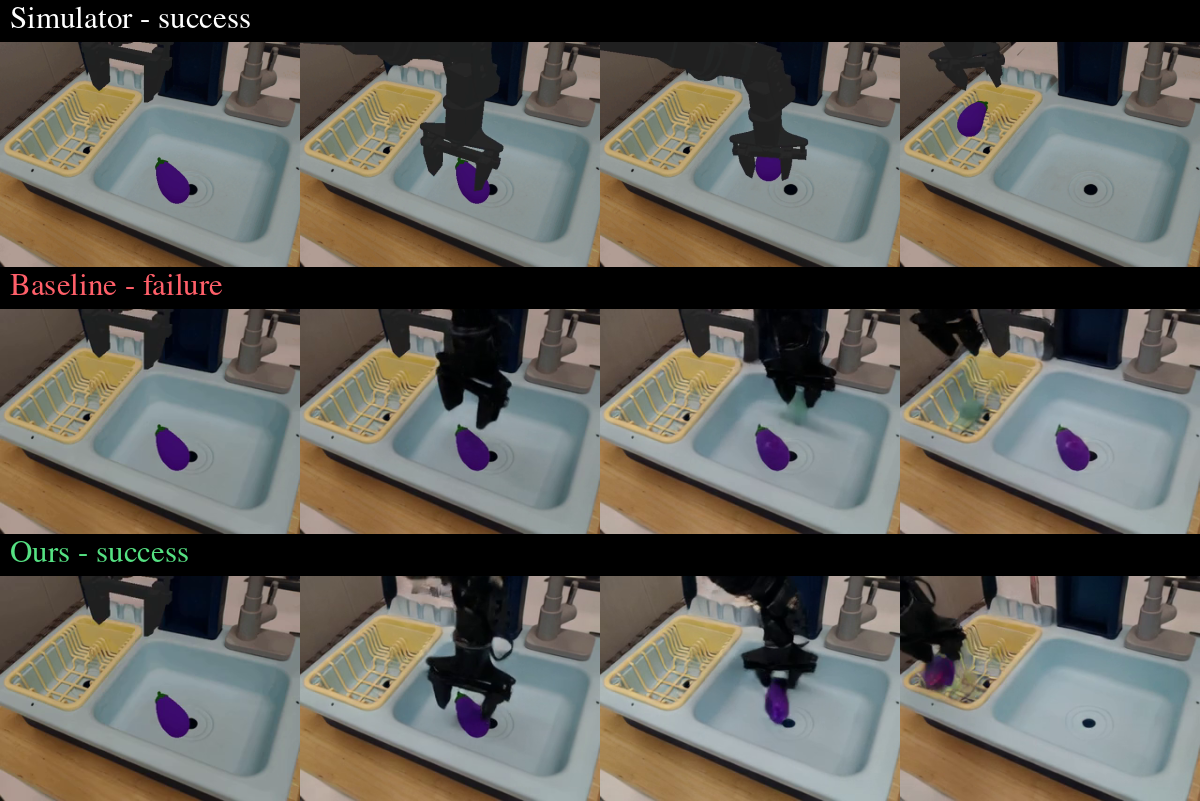}{(c) OpenVLA $\times$ Cosmos~2.5, eggplant}
  \caption{The simulator
  succeeds in all three episodes, but the unrefined Cosmos~2.5 rollout misses
  the transfer and predicts failure. \method{} rollouts
  restore the successful transfer, changing the outcome prediction from a
  false negative to a true positive. Panels~(a) and (c) also appear in
  Fig.~\ref{fig:supp-vla-object-hallucinations}.}
  \label{fig:supp-vla-corrected-outcomes}
\par}

\subsection{WorldOracle Manipulation Examples}
\label{sec:supp-worldoracle-positive-cases}
Figure~\ref{fig:supp-worldoracle-towel} shows one example per AgiBot G2 task in a $2\times2$ layout, using the ramp-down settings in Table~\ref{tab:supp-worldoracle-modulation}. Columns show three temporally ordered frames, with the reference and both predictions aligned by frame. Yellow brackets mark the gripper--object interaction regions.
\par\smallskip
\centering
\begin{minipage}[t]{0.49\textwidth}
\centering
{\small\bfseries (a) Towel hanging (Cosmos3, episode 3)\par}\vspace{4pt}
\includegraphics[width=\linewidth]{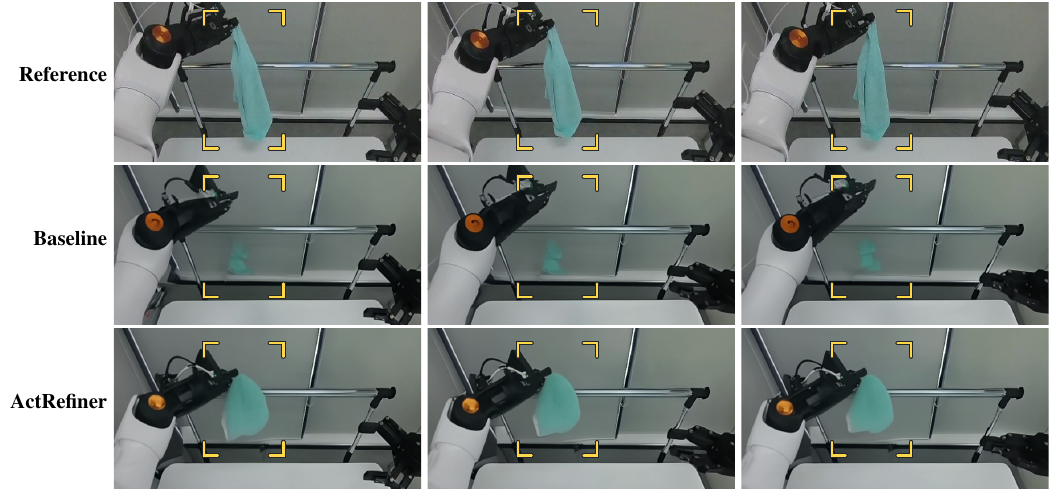}
\end{minipage}
\hfill
\begin{minipage}[t]{0.49\textwidth}
\centering
{\small\bfseries (b) Fruit picking (Cosmos3, episode 16)\par}\vspace{4pt}
\includegraphics[width=\linewidth]{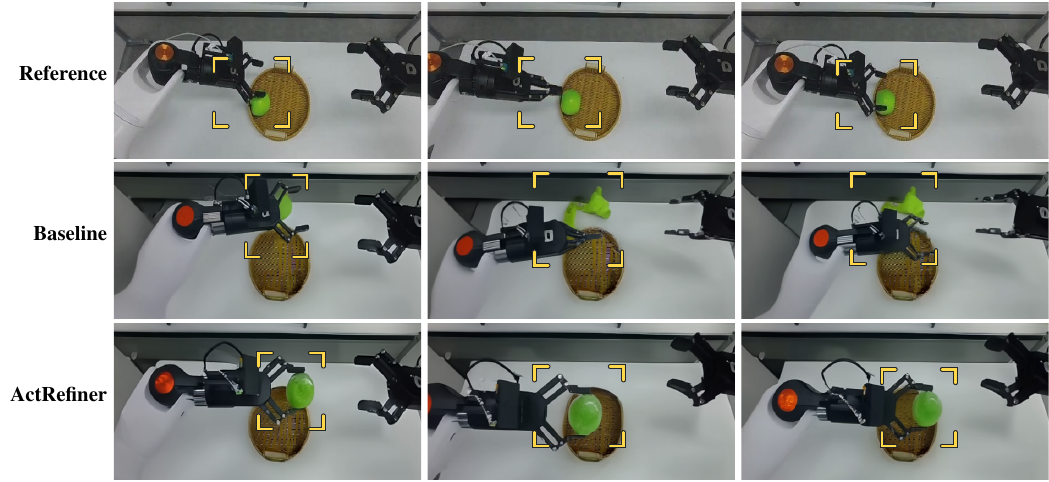}
\end{minipage}
\par\vspace{0pt}
\begin{minipage}[t]{0.49\textwidth}
\centering
{\small\bfseries (c) Water pouring (Cosmos3, episode 41)\par}\vspace{4pt}
\includegraphics[width=\linewidth]{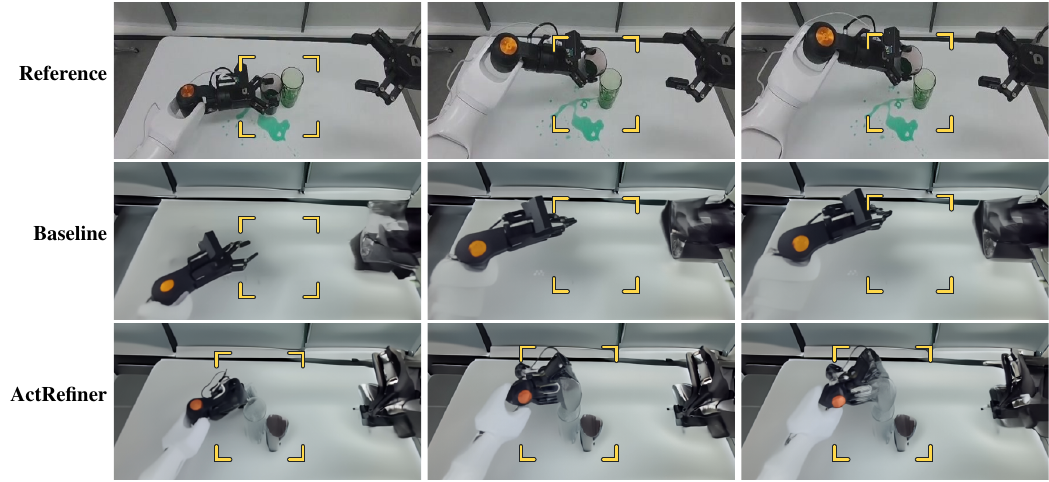}
\end{minipage}
\hfill
\begin{minipage}[t]{0.49\textwidth}
\centering
{\small\bfseries (d) Drawer pulling (BWM, episode 32)\par}\vspace{4pt}
\includegraphics[width=\linewidth]{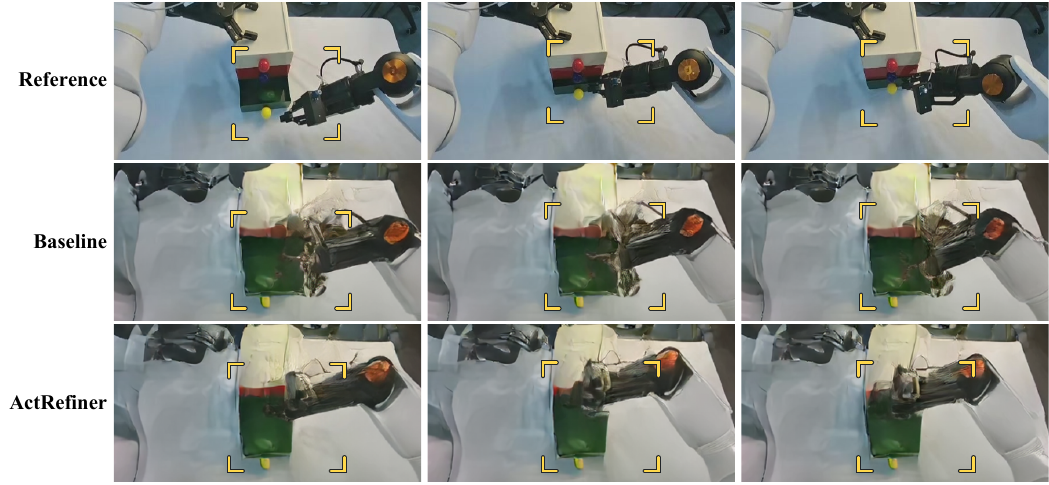}
\end{minipage}
\captionsetup{type=figure,hypcap=false}
\caption{\textbf{WorldOracle manipulation examples.}
\textbf{(a)} The baseline depicts the blue towel as a detached patch;
\method{} keeps a recognizable towel at the left gripper.
\textbf{(b)} The baseline deforms the green fruit; \method{} depicts a
compact fruit near the basket.
\textbf{(c)} Both cups disappear in the baseline. \method{} retains a cup
at the left gripper and another on the table, but does not reproduce the
reference spill.
\textbf{(d)} The baseline distorts the right gripper; \method{} preserves
a more distinct contour. Residual discrepancies concern towel length,
fruit size and position, and drawer opening.}
\label{fig:supp-worldoracle-towel}
\label{fig:supp-worldoracle-fruit}
\label{fig:supp-worldoracle-pouring}
\label{fig:supp-worldoracle-drawer}

\end{minipage}
}]

\end{document}

%% file: preamble.tex
\usepackage{algorithm}
\usepackage{algorithmic}
\usepackage{float}
\usepackage{colortbl}
\definecolor{impgreen}{rgb}{0.00,0.42,0.00}
\definecolor{impmutedgreen}{rgb}{0.30,0.48,0.30}
\definecolor{impred}{rgb}{0.75,0.00,0.00}
\definecolor{impgray}{rgb}{0.45,0.45,0.45}
\definecolor{widowxcolor}{RGB}{48,112,191}
\definecolor{agibotcolor}{RGB}{220,90,70}
\definecolor{gronecolor}{RGB}{142, 96, 190}

\usepackage{xcolor,graphicx,booktabs}

\definecolor{deltagreen}{RGB}{0,128,0}
\definecolor{deltared}{RGB}{190,30,45}

\usepackage{array,colortbl}

\definecolor{actrow}{gray}{0.94}

\newcommand{\scoregain}[2]{%
  #1\rlap{\textsubscript{\textcolor{deltagreen}{+#2}}}}
\newcommand{\scoreloss}[2]{%
  #1\rlap{\textsubscript{\textcolor{deltared}{-#2}}}}

\newcommand{\WidowXTag}{%
  \textsuperscript{\textcolor{widowxcolor}{\bfseries W}}}
\newcommand{\AgiBotTag}{%
  \textsuperscript{\textcolor{agibotcolor}{\bfseries A}}}
\newcommand{\GROneTag}{%
  \textsuperscript{\textcolor{gronecolor}{\bfseries G}}}

\definecolor{avgrow}{gray}{0.94}

\newcommand{\method}{ActRefiner}
\newcommand{\shortmethod}{ActRefiner}
\newcommand{\bench}{ActBench}
\newcommand{\shortbench}{ActBench}

